%% file: main.tex
\RequirePackage{fix-cm} %
\documentclass[10pt,twocolumn,letterpaper]{article}
\usepackage[pagenumbers]{cvpr}
\input{preamble}
\input{paper_config}
\definecolor{cvprblue}{rgb}{0.21,0.49,0.74}
\definecolor{linkred}{RGB}{190,44,20}
\usepackage[pagebackref,breaklinks,colorlinks,linkcolor=linkred,citecolor=cvprblue,urlcolor=cvprblue]{hyperref}
\hypersetup{pdftitle={\papertitle},pdfauthor={Oh Hyun-Bin, Kazuki Shimada, Yuhta Takida, Takashi Shibuya, Tae-Hyun Oh, Yuki Mitsufuji}}

\title{\papertitle}
\author{%
{\normalsize Oh Hyun-Bin$^{1,*}$ \quad Kazuki Shimada$^{2}$ \quad Yuhta Takida$^{2}$ \quad Takashi Shibuya$^{2}$ \quad Tae-Hyun Oh$^{3,\dagger}$ \quad Yuki Mitsufuji$^{2,\dagger}$}\\[0.4em]
{\normalsize $^{1}$POSTECH \quad $^{2}$Sony Group Corporation \quad $^{3}$KAIST}%
}

\makeatletter
\apptocmd{\@maketitle}{\input{figures/teaser_block}}{}{%
  \PackageError{caption-paper}{Could not attach the first-page teaser}{}
}
\makeatother

\begin{document}
\maketitle
{\renewcommand{\thefootnote}{\fnsymbol{footnote}}%
\footnotetext[1]{Work done during an internship at Sony.}%
\footnotetext[2]{Co-corresponding authors.}}
\input{sections/00_abstract}
\input{sections/01_introduction}
\input{sections/02_related_work}
\input{sections/03_reconstruction}
\input{sections/04_learning}
\input{sections/06_experiments}
\input{sections/07_conclusion}

\newpage
{\small
\bibliographystyle{ieeenat_fullname}
\bibliography{references}
}
\end{document}

%% file: preamble.tex
\usepackage[T1]{fontenc}
\usepackage{colortbl}
\usepackage{tabularx}
\usepackage{nicematrix}
\definecolor{oursrow}{RGB}{228,242,249}
\newcommand{\sodallm}{\mbox{SODA$_{\mathrm{rel}}$}}
\usepackage{tikz}
\usepackage{fontawesome5}
\usetikzlibrary{arrows.meta,calc}
\input{figures/styles}
\input{figures/styles_v3}
\newcommand{\captionremoved}{caption-removed}
\newcommand{\capnote}[1]{\textbf{Note:}~\textit{#1}}

%% file: figures/styles.tex
\definecolor{figInk}{HTML}{242B33}
\definecolor{figMuted}{HTML}{59636D}
\definecolor{figLine}{HTML}{B9C2C9}
\definecolor{figInput}{HTML}{147D73}
\definecolor{figInputLight}{HTML}{EDF7F4}
\definecolor{figProgram}{HTML}{AF5638}
\definecolor{figProgramLight}{HTML}{FFF2E9}
\definecolor{figModel}{HTML}{3C5E93}
\definecolor{figModelLight}{HTML}{EEF3FA}
\definecolor{figNeutral}{HTML}{F5F6F7}
\tikzset{
  figbox/.style={rectangle, rounded corners=2pt, draw=figLine,
    line width=.6pt, fill=white, align=center, inner sep=5pt,
    font=\sffamily\fontsize{9}{11}\selectfont, text=figInk},
  figinput/.style={figbox, draw=figInput, fill=figInputLight},
  figprogram/.style={figbox, draw=figProgram, fill=figProgramLight},
  figmodel/.style={figbox, draw=figModel, fill=figModelLight},
  figarrow/.style={-{Latex[length=1.7mm,width=1.2mm]},
    line width=.75pt, draw=figMuted, rounded corners=2pt},
  figpath/.style={line width=.75pt, draw=figMuted, rounded corners=2pt},
  figtrain/.style={figarrow, draw=figProgram, dashed},
  figreward/.style={figarrow, draw=figModel, dashed},
  figlabel/.style={font=\sffamily\fontsize{8}{10}\selectfont,
    text=figMuted, align=center, inner sep=2pt},
  figtitle/.style={font=\sffamily\bfseries\fontsize{10}{12}\selectfont,
    text=figInk, anchor=west, inner sep=0pt}
}

%% file: figures/styles_v3.tex
\definecolor{labInk}{HTML}{1A1A1A}
\definecolor{labDark}{HTML}{585858}
\definecolor{labMid}{HTML}{7F7F7F}
\definecolor{labLine}{HTML}{BFBFBF}
\definecolor{labPanel}{HTML}{F7F7F7}
\definecolor{labGray}{HTML}{EBEBEB}
\definecolor{labGreen}{HTML}{DFEDD7}
\definecolor{labBlue}{HTML}{D0E7FC}
\definecolor{labYellow}{HTML}{FFE5A6}
\definecolor{labPeach}{HTML}{FFC4A9}
\definecolor{labLavender}{HTML}{DDD6E6}
\definecolor{labPink}{HTML}{F6C9CB}
\definecolor{labRed}{HTML}{FD5151}
\definecolor{labMagenta}{HTML}{EA048B}
\definecolor{labAccent}{HTML}{1787E5}
\definecolor{labBrown}{HTML}{A9734F}
\definecolor{labGreenText}{HTML}{3B7D22}
\definecolor{labArrow}{HTML}{A6A6A6}
\definecolor{labCaption}{HTML}{FFE14D}
\newcommand{\labfont}{\fontfamily{Nunito-TLF}\fontseries{m}\fontshape{n}\selectfont}
\newcommand{\labbf}{\fontfamily{Nunito-TLF}\fontseries{b}\fontshape{n}\selectfont}

\tikzset{
  lmod/.style={rectangle, rounded corners=3pt, draw=none, align=center,
    font=\labbf\fontsize{7.5}{8.6}\selectfont, text=labInk, inner sep=3pt},
  lpanel/.style={rounded corners=6pt, fill=labPanel, draw=none},
  lpill/.style={rectangle, rounded corners=3.5pt, fill=labPeach, draw=none,
    font=\labbf\fontsize{7.6}{8.6}\selectfont, text=labInk, anchor=west,
    inner xsep=5pt, inner ysep=2.6pt},
  ltitle/.style={font=\labbf\fontsize{8.4}{9.6}\selectfont, text=labInk,
    anchor=west, inner sep=0pt},
  llabel/.style={font=\labbf\fontsize{7}{8}\selectfont, text=labInk,
    inner sep=1pt, align=center},
  lnote/.style={font=\labfont\fontsize{6.4}{7.4}\selectfont, text=labDark,
    inner sep=1pt, align=center},
  ltag/.style={rectangle, rounded corners=2pt, fill=labGray, draw=none,
    font=\labbf\fontsize{5.6}{6.4}\selectfont, text=labDark, inner xsep=2.5pt,
    inner ysep=1.6pt},
  larrow/.style={-{Triangle[length=1.55mm,width=1.55mm]}, line width=.85pt,
    draw=labInk, rounded corners=2pt},
  lline/.style={line width=.85pt, draw=labInk, rounded corners=2pt},
  ldash/.style={larrow, dash pattern=on 2.4pt off 1.6pt},
  lmag/.style={larrow, draw=labMagenta, dash pattern=on 2.4pt off 1.6pt},
  lflow/.style={-{Triangle[length=2.6mm,width=4.6mm]}, line width=2.6pt,
    draw=labArrow},
}
\newcommand{\labstrip}[4]{%
  \fill[labInk, rounded corners=1pt] (#1,#2) rectangle (#3,#4);%
  \pgfmathsetmacro{\labStripN}{int(floor((#3-#1-.08)/.17))}%
  \foreach \labk in {0,...,\labStripN}{%
    \fill[white] ({#1+.07+\labk*.17},{#2+.035}) rectangle ++(.085,.06);%
    \fill[white] ({#1+.07+\labk*.17},{#4-.095}) rectangle ++(.085,.06);}}%
\def\labwavelist{0.10,0.12,0.17,0.13,0.14,0.17,0.12,0.18,0.21,0.25,0.12,0.49,0.38,
0.83,0.77,0.37,0.97,0.95,0.75,0.71,0.42,0.32,0.60,0.32,0.37,0.37,0.25,0.41,0.37,
0.47,0.32,0.32,0.24,0.24,0.17,0.15,0.33,0.37,0.13,0.12,0.09,0.08,0.09,0.07,0.15,
0.11,0.16,0.11,0.17,0.16,0.06,0.08,0.15,0.30,0.43,0.26,0.17,0.31,0.34,0.20,0.16,
0.21,0.36,0.31,0.15,0.18,0.14,0.13,0.29,0.15,0.22,0.19,0.13,0.21,0.12,0.23,0.14,
0.22,0.07,0.08,0.16,0.16,0.11,0.20,0.11,0.15,0.23,0.21,0.12,0.30}
\newcommand{\labwave}[4]{%
  \draw[labInk, line width=.3pt] (#1,#3) -- (#2,#3);%
  \foreach \labA [count=\labI] in \labwavelist{%
    \fill[labInk] ({#1+(\labI-1)*(#2-#1)/90},{#3-#4*\labA}) rectangle
      ++({.62*(#2-#1)/90},{2*#4*\labA});}}%
\newcommand{\labdoc}[4]{%
  \filldraw[fill=white, draw=labMid, line width=.5pt]
    (#1,#2) -- (#3,#2) -- (#3,{#4-.24}) -- ({#3-.24},#4) -- (#1,#4) -- cycle;%
  \filldraw[fill=labGray, draw=labMid, line width=.5pt, line join=round]
    ({#3-.24},#4) -- ({#3-.24},{#4-.24}) -- (#3,{#4-.24}) -- cycle;}%
\newcommand{\labswatch}[1]{{\setlength{\fboxsep}{0pt}\setlength{\fboxrule}{.45pt}%
  \raisebox{-.4pt}{\fcolorbox{labInk}{#1}{\rule{0pt}{5pt}\rule{6pt}{0pt}}}}}%

%% file: paper_config.tex
\newcommand{\papertitle}{Learning Editorial Decisions as Executable Caption Programs\texorpdfstring{\\}{ }for Unscripted Entertainment}

%% file: figures/teaser_block.tex
\begin{center}
\begin{minipage}{\textwidth}
\centering
\resizebox{\linewidth}{!}{\input{figures/teaser_v7}}
\captionsetup{hypcap=false}
\captionof{figure}{\textbf{From scene context to an editable caption track.}
P2 says ``It's not spicy'' but reaches for water, a contrast that calls for
commentary beyond transcription.
Without a caption draft or per-caption instructions, the MLLM decides the
caption's wording, display time, and visual appearance as an executable
program whose fields remain editable; a deterministic renderer draws it on
the input video.}
\label{fig:teaser}
\end{minipage}
\end{center}

%% file: figures/teaser_v7.tex
\begingroup%
\def\capX{785}\def\capY{392}\def\capSize{145}\def\capAngle{-8}%
\definecolor{capFill}{HTML}{FFF6E3}%
\definecolor{capFillB}{HTML}{FFD84D}%
\definecolor{capOutline}{HTML}{1B1B3A}%
\pgfmathsetmacro{\capFigX}{13.50+3.50*\capX/1280}%
\pgfmathsetmacro{\capFigY}{1.45+(3.50*2/3)*(1-\capY/720)}%
\pgfmathsetmacro{\capPt}{\capSize*0.07751}%
\pgfmathsetmacro{\capRadius}{\capPt/32}%
\pgfmathsetmacro{\capRot}{-\capAngle}%
\pgfmathtruncatemacro{\capAngleAbs}{abs(\capAngle)}%
\pgfmathtruncatemacro{\capAngleNeg}{\capAngle<0}%
\newcommand{\labscene}[4]{%
 \begin{scope}%
  \clip (#1,#2) rectangle ++(#3,{2*#3/3});%
  \pgfmathsetlengthmacro{\labSceneW}{2*#3 cm}%
  \node[anchor=south west, inner sep=0pt] at ({#1-#4*#3},#2)%
   {\includegraphics[width=\labSceneW]{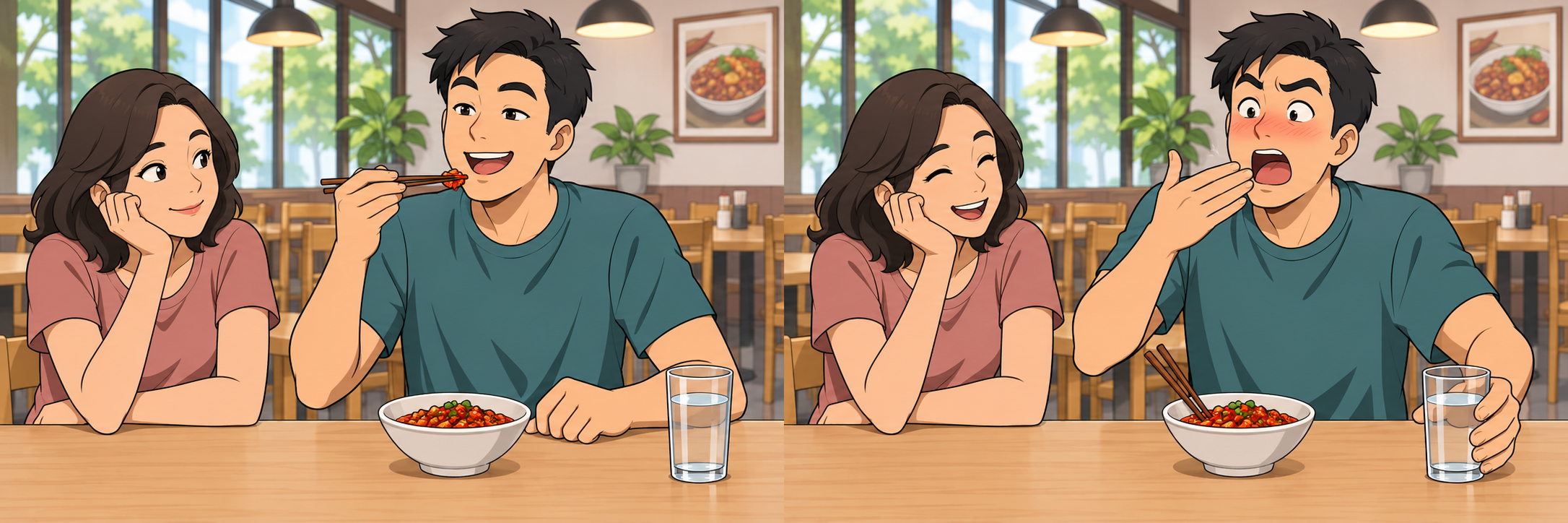}};%
 \end{scope}}%
\newcommand{\labcaption}{%
  \foreach \capA in {0,22.5,...,337.5}
    \node[inner sep=0pt, text=capOutline, rotate=\capRot,
      font=\fontfamily{Nunito-TLF}\fontseries{eb}\selectfont\fontsize{\capPt pt}{\capPt pt}\selectfont]
      at ($(\capFigX,\capFigY)+(\capA:\capRadius pt)$) {Instant regret};%
  \node[inner sep=0pt, text=capFill, rotate=\capRot,
    font=\fontfamily{Nunito-TLF}\fontseries{eb}\selectfont\fontsize{\capPt pt}{\capPt pt}\selectfont]
    at (\capFigX,\capFigY) {\textcolor{capFill}{Instant} \textcolor{capFillB}{regret}};}%
\begin{tikzpicture}[x=1cm, y=1cm]
\path[use as bounding box] (0,0) rectangle (17.40,4.42);

\fill[labPanel, rounded corners=6pt] (0,.40) rectangle (6.80,4.42);
\fill[labPanel, rounded corners=6pt] (7.20,.40) rectangle (11.45,4.42);
\fill[labPanel, rounded corners=6pt] (13.10,.40) rectangle (17.40,4.42);
\node[lpill] at (.14,4.17) {Audiovisual Context};
\node[lpill] at (7.34,4.17) {Editorial Decisions};
\node[lpill] at (13.24,4.17) {Captioned Video};

\node[llabel, text=labBrown, anchor=east] at (1.30,3.02) {Video};
\node[llabel, text=labBrown, anchor=east] at (1.30,1.66) {Audio};
\node[llabel, text=labBrown, anchor=east] at (1.30,1.13) {Transcript};
\begin{scope}[xshift=.5cm]
\labstrip{.90}{2.19}{5.90}{3.85}
\labscene{1.03}{2.32}{2.10}{0}
\labscene{3.67}{2.32}{2.10}{1}
\fill[white] (3.19,2.32) rectangle (3.61,3.72);
\node[font=\labbf\fontsize{9}{9}\selectfont, text=labInk] at (3.40,3.02) {$\cdots$};
\foreach \x/\y/\p in {1.255/3.50/P1, 2.29/3.61/P2, 3.88/3.50/P1, 4.94/3.61/P2}
 \node[ltag, fill=labInk, text=white] at (\x,\y) {\p};
\node[lnote, font=\labfont\itshape\fontsize{6.4}{7.4}\selectfont] at (4.72,2.03) {reaches for water};
\labwave{.90}{5.90}{1.66}{.18}
\filldraw[fill=white, draw=labLine, line width=.5pt, rounded corners=3pt] (.90,.96) rectangle (3.13,1.30);
\node[anchor=west, inner sep=0pt, font=\labfont\fontsize{7}{8}\selectfont] at (1.00,1.13)
 {\labbf P2\enspace\labfont\itshape ``It's not spicy.''};
\node[lnote, font=\labfont\itshape\fontsize{6.2}{7}\selectfont] at (3.40,.62)
 {No caption draft or per-caption instructions};
\end{scope}

\node[lmod, fill=labLavender, minimum width=3.81cm, minimum height=.62cm,
 font=\labbf\fontsize{9}{10}\selectfont] (model) at (9.325,3.60) {MLLM};
\labdoc{7.50}{.62}{11.15}{2.98}
\node[anchor=west, inner sep=0pt, font=\labbf\fontsize{6.9}{8}\selectfont, text=labInk] at (7.70,2.60) {Executable Caption Program};
\foreach \y/\k/\v in {2.22/Wording/{\textcolor{labRed}{\itshape ``Instant regret''}},
                      1.88/{Display Time}/{1.4--3.0 s},
                      1.54/Position/{(\capX, \capY)},
                      1.20/{Size\,$\cdot$\,Rotation}/{\capSize\ px, \ifnum\capAngleNeg=1 --\fi\capAngleAbs\textdegree},
                      .86/Color/{\labswatch{capFill}\,\labswatch{capFillB}\ fill, \labswatch{capOutline}\ outline}}{
 \node[anchor=west, inner sep=0pt, font=\labfont\fontsize{7}{8.2}\selectfont] at (7.70,\y)
  {\textbullet\enspace\labbf \k:\labfont\enspace\v};}

\labstrip{13.37}{1.32}{17.13}{3.913}
\labscene{13.50}{1.45}{3.50}{1}
\labcaption
\draw[labLine, line width=.8pt] (13.50,1.00) -- (17.00,1.00);
\fill[labRed, rounded corners=1pt] (15.133,.94) rectangle (17.00,1.06);
\node[lnote, anchor=north] at (13.50,.88) {0 s};
\node[lnote, anchor=north] at (16.07,.88) {visible 1.4--3.0 s};

\node[lmod, fill=labGray, minimum width=1.25cm, minimum height=.56cm] (render) at (12.27,2.20) {Renderer};
\draw[lflow] (6.84,3.60) -- (7.42,3.60);
\draw[larrow] (model.south) -- (9.325,3.00);
\draw[larrow] (11.15,2.20) -- (render.west);
\draw[larrow] (render.east) -- (13.35,2.20);
\draw[larrow, draw=labDark] (6.20,.40) -- (6.20,.17) -- (12.27,.17) -- (render.south);
\node[lnote, fill=white, inner sep=1.5pt] at (9.33,.17) {input video};
\end{tikzpicture}%
\endgroup%

%% file: sections/00_abstract.tex
\begin{abstract}
In unscripted entertainment, editors add on-screen captions to convey dialogue,
emphasize reactions, and comment on events.
Producing these captions is labor-intensive: editors must repeatedly select
moments, write the text, and coordinate its display times and visual appearance.
We present a framework that learns to make these decisions from what
participants say and do, how events unfold, and where people appear on screen.
The model outputs a caption program: a set of instructions specifying what
each caption says, when it appears, and how it is displayed.
We construct training pairs by recovering caption programs from edited videos
and removing those captions and graphics to obtain
caption-removed inputs.
Trained on these pairs, an audiovisual multimodal large language model (MLLM)
first predicts caption wording and display times and then their appearance
from video, audio, timestamped transcripts, and information linking speech
to visible participants.
A deterministic renderer draws the predicted program on the input video,
producing editable caption tracks without generating new footage.
On held-out episodes of Korean and Japanese entertainment shows, our model
outperforms transcription-based captioning, zero-shot MLLMs, and editing
agents in caption wording, display times, placement, size, and color.
\textcolor{gray}{Code will be released.}
\end{abstract}

%% file: sections/01_introduction.tex
\section{Introduction}
\label{sec:introduction}
Unscripted entertainment shows are built around participants' conversations,
activities, and spontaneous reactions.
Editors add on-screen text to convey dialogue, emphasize reactions, and comment
on events. We refer to this text as \emph{editorial captions}, known as
\emph{telops} in Asian television~\cite{lee2016telops,sasamoto2017telop}.
Captions in the same language as the speech support comprehension and
memory~\cite{gernsbacher2015captions}, while editorial captions can draw
attention to information and emotions that guide viewers' interpretation of a
scene~\cite{sasamoto2017telop}.
Suppose an illustrative scenario in \cref{fig:teaser}, where
a participant says ``It's not spicy'' and immediately reaches for
water.
An editor might place ``Instant regret'' beside the participant as the reaction
unfolds, turning the contrast between speech and action into a visual punchline.
Producing these captions is labor-intensive: editors must repeatedly select
moments, write or adapt the text, and coordinate its display times and visual
appearance~\cite{hwang2026capsmith}.
We aim to automate these decisions while allowing editors to revise the captions directly.

Recent methods automate complementary parts of this workflow, including speech
transcription~\cite{baevski2020wav2vec,radford2023whisper}, describing events
and identifying when they occur~\cite{krishna2017dense,yang2023vid2seq}, and
placing supplied subtitles according to the speaker's
location~\cite{hu2014speaker}.
Language-guided editing systems and agents translate user requests into video
edits~\cite{tilekbay2024expressedit,sandoval2025editduet} and refine caption
drafts using the video's narrative context~\cite{hwang2026capsmith}.
Generative video-editing models offer another approach, synthesizing edited
video from user instructions~\cite{lin2026kiwiedit,decart2025lucyedit}.
Our focus is to predict the caption track itself: the sequence of captions
shown over a video, including their wording, display times, and visual
appearance.
The model must choose these captions from the video and audio, without a
separate instruction or draft for each caption.

These choices depend on audiovisual context: what participants say, how they
say it, and the actions and reactions visible on screen.
They also depend on how events unfold over time and where people and objects
appear in the frame.
Recognizing these signals, however, does not determine which caption to add.
A model may correctly transcribe a remark and recognize a surprised reaction
without deciding whether to quote the remark, emphasize the reaction, or add
an editorial comment.
Nor does the time of the remark determine how long the caption should remain
visible or where it should be placed.
The task is therefore to turn an understanding of the scene into
decisions about caption wording, display times, and visual appearance.

We learn these decisions by training a model to generate an executable
\emph{caption program}: a set of rendering instructions for the caption track.
Each program specifies the text, start and end times, screen position, size,
color, and rotation of its captions.
The model first predicts caption wording, display times, and line grouping,
and then each caption's appearance, using separate adapters on one frozen
backbone.
We build on audiovisual multimodal large language models
(MLLMs), which process video, audio, and
text~\cite{xu2025qwen3omni}.
The model also receives timestamped transcripts and automatically obtained
person information linking utterances to visible participants.
Rather than generating video pixels, it predicts the caption program.
A deterministic renderer then draws the captions on the input video by
following those instructions.
The output is an editable caption track: its text, display times, and visual
appearance can be changed without regenerating the footage.
We call this framework \emph{Learning Editorial Decisions} (LED).

To obtain training examples, we reconstruct caption programs from edited
entertainment videos.
We identify the editorial captions, recover their wording, display times, and
visual appearance, and encode them as programs in a common rendering format.
We remove those captions and their accompanying graphics to construct
\emph{caption-removed input videos}, while retaining the audio and preserving
program logos and text that belongs to the filmed scene.
Each input video, together with its transcript and person information, is
paired with the reconstructed program as the training target.
Rendering that program lets us inspect the target captions on the input video.
At inference, the model predicts new captions from the input video and audio;
the original editorial captions are not provided.

We evaluate on held-out episodes of Korean and Japanese entertainment shows.
Mirroring editing practice, where each show's editors follow its own
conventions, we train one model per show without manual annotation.
On both shows, our model matches reference caption wording and display times
more closely than transcription-based captioning, zero-shot MLLMs, and editing
agents, which receive task instructions but no caption supervision, and it
places, sizes, and colors captions closer to the references.
In a user study, raters prefer our captions overall to every baseline in both languages.
Whereas direct transcription displays spoken words at their utterance times,
our model learns what to display, when, and how from edited captions.
Our main contributions are summarized as follows:
\begin{itemize}
  \item We formulate caption editing for unscripted entertainment shows as
  learning what to display, when to display it, and how it should look from
  participants' speech, actions, and positions over time.
  \item We develop a data pipeline that pairs caption-removed
  videos with reconstructed caption programs, allowing the training targets
  to be rendered and inspected.
  \item We introduce a two-stage MLLM framework that predicts caption content and then appearance conditioned on it, and renders the resulting
  programs as editable caption tracks. On Korean and Japanese entertainment
  shows, it improves content, timing, and appearance over
  transcription, zero-shot MLLM, and editing-agent baselines.
\end{itemize}

%% file: sections/02_related_work.tex
\section{Related Work}
\label{sec:related_work}

\paragraph{Dense and Audio-Visual Video Captioning.}
Dense video captioning localizes events in untrimmed videos and describes
each event~\cite{krishna2017dense}.
PDVC~\cite{wang2021pdvc} decodes event intervals and descriptions in
parallel, Vid2Seq~\cite{yang2023vid2seq} emits timestamps and text as one
sequence, and bi-modal transformers also encode the audio
track~\cite{iashin2020better}.
MLLMs extend this to instruction following:
TimeChat~\cite{ren2024timechat} grounds video understanding in time, and
TimeChat-Captioner~\cite{yao2026timechatcaptioner} writes timestamped
audio-visual scene scripts that include dialogue.
These methods aim to cover what happens, whereas editorial captions select
a few moments to quote, emphasize, or comment on, and their display
intervals need not match the underlying events.
We evaluate instruction-following audiovisual MLLMs as zero-shot baselines
and learn this selection and timing from edited examples.

\paragraph{Caption Placement and Appearance.}
Prior work on caption appearance starts from known text.
Speaker-following subtitles~\cite{hu2014speaker} and dynamic
captioning~\cite{hong2010dynamic} place a given script near the speaking
person, and expressive captions render prosody and emotion
visually~\cite{delacerdapataca2023visualization}.
Text de-rendering recovers editable typography from images of existing
text~\cite{shimoda2021derendering}.
We instead predict which captions to add along with their position, size,
color, and rotation, supervised by caption programs recovered from finished
shows.

\paragraph{Language-Guided and Generative Video Editing.}
Language-guided editing systems turn user requests into edits.
LAVE~\cite{wang2024lave} and EditDuet~\cite{sandoval2025editduet} plan and
assemble clip sequences, ExpressEdit~\cite{tilekbay2024expressedit} maps
language and sketches to edit parameters, and UniVA~\cite{liang2025univa}
orchestrates tools for multi-step video requests.
CapSmith~\cite{hwang2026capsmith} helps creators refine their own caption
drafts using narrative context, and generative editors such as
Kiwi-Edit~\cite{lin2026kiwiedit} and Lucy Edit~\cite{decart2025lucyedit}
synthesize edited pixels from instructions.
In each case, the user supplies the request, draft, or instruction.
Like Pardo~\etal~\cite{pardo2021learning}, who learn cut cues from edited
movies, we learn from finished shows: our model proposes overlay caption
edits from audiovisual context without per-caption requests and outputs an editable caption track, not pixels.

%% file: sections/03_reconstruction.tex
\section{Editorial Caption Reconstruction}
\label{sec:data}
\begin{figure*}[t]
 \centering
 \resizebox{\textwidth}{!}{\input{figures/data_pipeline_v21}}
 \caption{\textbf{Editorial caption reconstruction.}
 \emph{Caption recovery} (\cref{sec:recovery}) localizes editorial captions,
 tracks their regions and visible intervals over time, recovers their wording
 and line timing, and estimates their appearance, yielding the reference
 program $P^{\mathrm{ref}}$; $(x,y)$, $s$, and $\alpha$ denote position, size,
 and rotation. \emph{Input preparation} (\cref{sec:pairs}): video inpainting
 removes the tracked caption masks (red) while keeping persistent show
 identifiers such as logos, giving the caption-removed video $\widetilde V$;
 speech--person association transcribes utterances, groups faces into person
 identifiers, and links each utterance to its speaker by lip synchronization
 (active speaker) or, when the speaker is off screen, by voice similarity.
 The renderer $\mathcal R$ executes $P^{\mathrm{ref}}$ on
 $\widetilde V$ to give the rendered reference $Y^{\mathrm{ref}}$
 (\cref{eq:target}). Thick arrows carry inputs, thin arrows pass results, and
 gray tags give each off-the-shelf tool and its role.}
 \label{fig:data_pipeline}
\end{figure*}
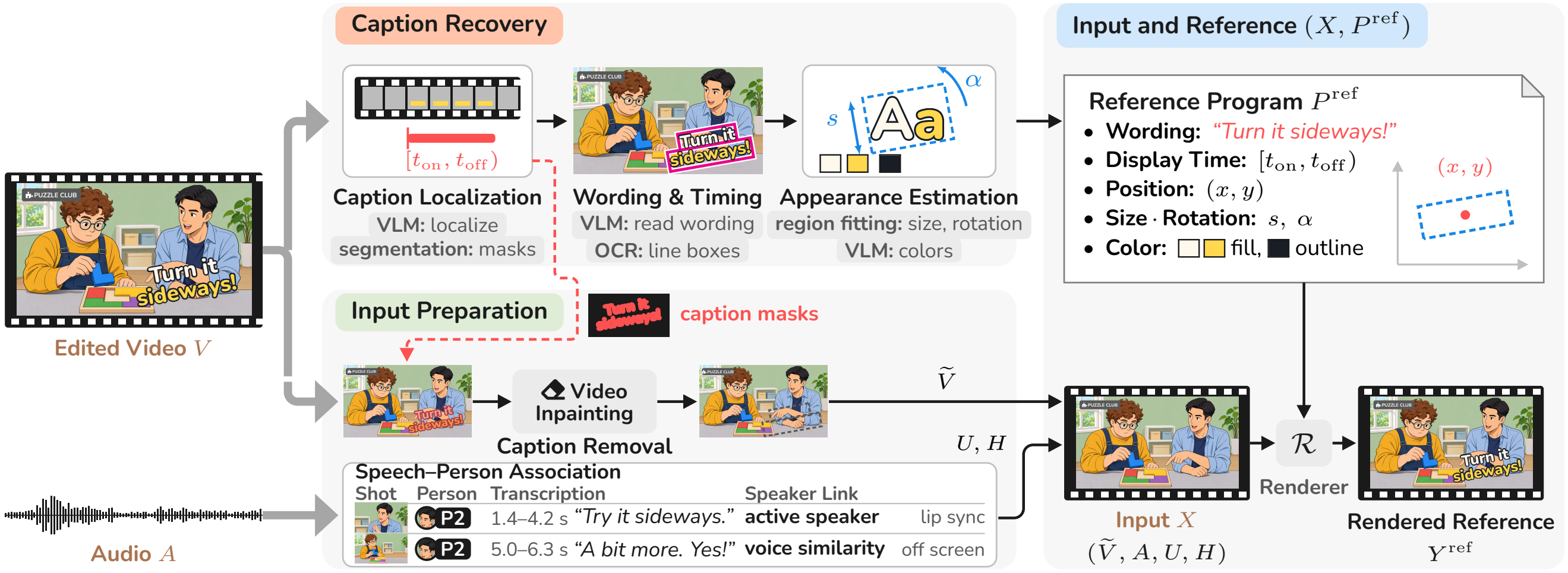
Our framework constructs paired supervision by recovering editorial captions
and their audiovisual context from finished shows (\cref{fig:data_pipeline}).
We first define an executable program that represents caption wording,
display times, and visual appearance (\cref{sec:task}).
We then recover these decisions from captions observed across video frames
(\cref{sec:recovery}).
Finally, we prepare the caption-removed input video, transcripts, and person
information, and render the reconstructed program for inspection
(\cref{sec:pairs}).

\subsection{Executable Caption Programs}
\label{sec:task}
A \emph{caption program} specifies what text to display, when it appears,
and how it is placed and styled on screen.
We write $P=(e_1,\ldots,e_N)$ for a program containing $N$ caption events,
where each event $e_i$ is a caption item with one or more lines.
Each line specifies its wording, display intervals, position, and fill and
outline colors. Colors can vary within a line to emphasize individual words.
Lines with a shared visual style form a \emph{text group}, whose members
share font size and rotation while retaining their own positions and display
intervals. This keeps a multiline caption visually consistent even when its
lines appear at different times.

Positions and sizes are expressed in the coordinates of the final output
frame, not the resized frames supplied to the model.
Thus, changing the model's input resolution does not change where a caption
is drawn or how large it appears in the output video.
A deterministic renderer $\mathcal R$ executes the program by drawing the
active lines on each frame.
We denote a reconstructed reference program by $P^{\mathrm{ref}}$ and a
program predicted by the learned model by $\widehat P$.
$P^{\mathrm{ref}}$ serves as the training target and evaluation reference.

\subsection{Spatiotemporal Caption Recovery}
\label{sec:recovery}
\noindent\textbf{Editorial caption localization.}
Editorial captions must be distinguished from text already belonging to the
scene or the show's persistent presentation.
A vision--language model (VLM)~\cite{bai2025qwen3vl} localizes candidate text overlays and examines
their surrounding context across multiple frames.
We retain scene text, such as signs, and persistent show identifiers, such as
logos and segment headers, while recovering captions that convey dialogue,
reactions, or commentary about the scene, using contextual
classification~\cite{qwen2026qwen38}.
Box-guided video segmentation~\cite{carion2025sam3} tracks the selected
caption regions over time, providing their spatial extent and visibility.

\noindent\textbf{Wording and timing recovery.}
An executable caption must preserve both its wording and the display
intervals of its lines.
We combine VLM readings with optical character recognition
(OCR)~\cite{cui2026ppocrv5}: the VLM supplies wording, while OCR supplies
oriented text boxes and line breaks.
We associate the readings with these boxes and recover when each line
appears and disappears, preserving sequential line entrances and text
replacements in their original temporal order.
The recovered lines and OCR geometry provide the basis for appearance estimation.

\noindent\textbf{Visual appearance estimation.}
To retain the composition of multiline captions, we fit lines in the same
text group jointly to their observed region.
OCR geometry initializes size, position, and rotation; the joint fit shares
size and rotation while adjusting line positions and spacing.
A VLM~\cite{qwen2026qwen38} estimates fill and outline colors from enlarged line images, including
color changes within a line.
Together, these estimates recover how text is arranged and emphasized, not
only what it says.

\subsection{Input and Reference Construction}
\label{sec:pairs}
\noindent\textbf{Caption removal.}
Given an edited video $V$, we remove its editorial captions and accompanying
graphics with video inpainting~\cite{zi2025minimax} to obtain a
\captionremoved{} input video $\widetilde V$.
The removal regions follow each caption's changing extent and display times.
Scene text and persistent show identifiers are preserved, as are the original
broadcast audio and its synchronization with the video.
A separate VLM pass~\cite{qwen2026qwen38} checks sampled frames after removal for remaining text,
graphic fragments, and visible restoration artifacts.
A control experiment shows that predictions do not rely on inpainting artifacts in the input video.

\noindent\textbf{Speech--person association.}
Caption selection and placement require linking what is said to who says it
and where that person appears.
Audio-visual speaker tracking methods have localized and tracked visible
speakers within a clip~\cite{wang2026avtrack}.
However, caption learning also requires linking each utterance to a person
identity that persists across the clips of a source video, even when the
speaker is off screen.
We therefore use a modular pipeline that grounds each association in audio--lip
synchronization, face identity, or voice similarity, allowing the evidence
for a speech--person link to be checked independently.
An automatic speech recognition (ASR) and speaker diarization
model, MOSS Transcribe Diarize (MOSS)~\cite{yu2026moss}, produces transcribed utterances, timestamps, and
local speaker labels from the source audio.
We detect and track faces~\cite{zhang2017s3fd,liao2025lrasd} and group their
appearance embeddings~\cite{deng2019arcface}
across the available source video, assigning a consistent identifier to each
person group.
An audiovisual active-speaker detector~\cite{liao2025lrasd} estimates which
visible face is speaking during each utterance, linking the transcript to a
person and screen position.
These face-linked utterances provide voice examples for each person.
When a known speaker is not visible in the current shot, speaker-embedding
similarity~\cite{yakovlev2026redimnet2} can connect an utterance to these
previously established voice examples.
The resulting identifiers connect speech, face examples, and screen
positions.

\noindent\textbf{Reference rendering and validation.}
Rendering makes the reconstructed caption programs visually inspectable.
We use a shared font specification for each language and an outline width
proportional to font size, separating editorial decisions from exact
source-font identification.
Wording, display times, layout, size, rotation, and color remain explicit
program variables.
For frame time $t$, the rendered reference frame $Y^{\mathrm{ref}}_t$ is
obtained by executing the reference program on the input frame $\widetilde V_t$:
\begin{equation}
 Y^{\mathrm{ref}}_t=\mathcal R(\widetilde V_t,P^{\mathrm{ref}};t).
\label{eq:target}
\end{equation}
Each example stores the input video, synchronized audio, transcript,
person information, and program, together with its rendered reference.
Quality checks assess caption completeness, display intervals, and layout
consistency.
We also verify that encoding and decoding a program reproduces the same
rendered frames, ensuring that the serialized learning target and its visual
execution agree.
All inputs and targets refer to the same source and time interval.

%% file: figures/data_pipeline_v21.tex
\begingroup%
\definecolor{capWhite}{HTML}{FFF8EC}%
\definecolor{capYellow}{HTML}{FFD84D}%
\definecolor{capOut}{HTML}{191D25}%
\colorlet{capRed}{labRed}%
\tikzset{canvas/.style n args={3}{shift={(#1,{#2+#3*0.5625})},
  x={({#3*1cm/1600},0)}, y={(0,{-#3*1cm/1600})}},
  mtitle/.style={font=\labbf\fontsize{7.8}{9}\selectfont, text=labInk, inner sep=0pt},
  mbox/.style={fill=white, draw=labLine, line width=.5pt, rounded corners=3pt},
  ptag/.style={rectangle, rounded corners=1.6pt, fill=labInk, text=white,
    font=\labbf\fontsize{7}{7.5}\selectfont, inner xsep=2.2pt, inner ysep=1.4pt},
  note/.style={font=\labfont\fontsize{7}{8}\selectfont, text=labDark, inner sep=0pt}}%
\newcommand{\fplate}[4]{%
 \node[anchor=south west, inner sep=0pt] at (#2,#3)%
  {\includegraphics[width=#4cm]{figures/assets/#1}};}%
\newcommand{\fcapfont}[1]{\fontfamily{Nunito-TLF}\fontseries{eb}\selectfont\fontsize{#1pt}{#1pt}\selectfont}%
\def\capAng{10}%
\newcommand{\fcaption}[2]{%
 \pgfmathsetmacro{\fcs}{150*#1/1600*28.4528}%
 \pgfmathsetmacro{\fcr}{max(\fcs/18,0.22)}%
 \foreach \fa in {0,22.5,...,337.5}{%
  \node[inner sep=0pt, rotate=\capAng, text=capOut, font=\fcapfont{\fcs}] at ($(1137.0,586.1)+(\fa:\fcr pt)$) {Turn it};%
  \node[inner sep=0pt, rotate=\capAng, text=capOut, font=\fcapfont{\fcs}] at ($(1163.0,733.9)+(\fa:\fcr pt)$) {sideways!};}%
 \node[inner sep=0pt, rotate=\capAng, text=capWhite, font=\fcapfont{\fcs}] (#2a) at (1137.0,586.1) {Turn it};%
 \node[inner sep=0pt, rotate=\capAng, text=capYellow, font=\fcapfont{\fcs}] (#2b) at (1163.0,733.9) {sideways!};}%
\newcommand{\fmask}[3]{%
 \pgfmathsetmacro{\fcs}{150*#1/1600*28.4528}%
 \pgfmathsetmacro{\fcr}{max(\fcs/12,0.35)}%
 \begin{scope}[opacity=#3, transparency group]
 \foreach \fa in {0,30,...,330}{%
  \node[inner sep=0pt, rotate=\capAng, text=#2, font=\fcapfont{\fcs}] at ($(1137.0,586.1)+(\fa:\fcr pt)$) {Turn it};%
  \node[inner sep=0pt, rotate=\capAng, text=#2, font=\fcapfont{\fcs}] at ($(1163.0,733.9)+(\fa:\fcr pt)$) {sideways!};}%
 \end{scope}}%
\newcommand{\flinebox}[3]{%
 \pgfmathsetmacro{\fcs}{150*#1/1600*28.4528}%
 \node[draw=capRed, line width=.7pt, dash pattern=on 1.8pt off 1pt, rotate=\capAng,
  inner sep=1.4pt, text opacity=0, font=\fcapfont{\fcs}] at #2 {#3};}%
\newcommand{\flogo}[1]{%
 \pgfmathsetmacro{\fls}{44*#1/1600*28.4528}%
 \fill[labDark, rounded corners=.6pt] (36,30) rectangle (440,118);%
 \node[inner sep=0pt, text=white, font=\labbf\fontsize{\fls pt}{\fls pt}\selectfont]
  at (238,75) {\faPuzzlePiece\,PUZZLE CLUB};}%
\newcommand{\fface}[9]{%
 \pgfmathsetmacro{\fk}{2*#3/max(#7-#5,#8-#6)}%
 \begin{scope}
  \clip (#1,#2) circle (#3);
  \node[anchor=north west, inner sep=0pt]
   at ({#1-\fk*(#5+#7)/2},{#2+\fk*(#6+#8)/2})
   {\pgfmathsetmacro{\fiw}{\fk*1600}\includegraphics[width=\fiw cm]{figures/assets/#4}};
 \end{scope}
 \draw[#9, line width=.7pt] (#1,#2) circle (#3);}%
\newcommand{\ftext}[4]{%
 \filldraw[fill=white, draw=labLine, line width=.5pt, rounded corners=1.5pt] (#1,#2) rectangle (#3,#4);
 \fill[labMid] ({#1+.07},{#2+(#4-#2)*.62}) rectangle ({#3-.07},{#2+(#4-#2)*.62+.04});
 \fill[labMid] ({#1+.07},{#2+(#4-#2)*.28}) rectangle ({#1+(#3-#1)*.62},{#2+(#4-#2)*.28+.04});}%
\newcommand{\futt}[5]{%
 \filldraw[fill=labGray, draw=labMid, line width=.5pt, rounded corners=1.5pt] (#1,#2) rectangle (#3,#4);
 \pgfmathsetmacro{\ua}{#1+.06}\pgfmathsetmacro{\ub}{#3-.06}\pgfmathsetmacro{\uc}{(#2+#4)/2}\pgfmathsetmacro{\ud}{(#4-#2)*.36}
 \labwave{\ua}{\ub}{\uc}{\ud}
 \node[anchor=south, inner sep=1pt, font=\fontsize{7.4}{8}\selectfont, text=labInk] at ({(#1+#3)/2},#4) {#5};}%
\newcommand{\foboxes}[1]{%
 \pgfmathsetmacro{\fcs}{150*#1/1600*28.4528}%
 \begin{scope}
 \clip (0,0) rectangle (1600,900);
 \foreach \fw/\fc in {1.8pt/white, .9pt/labMagenta}{%
  \node[draw=\fc, line width=\fw, rotate=\capAng, inner sep=.45pt, text opacity=0, font=\fcapfont{\fcs}] at (1137.0,586.1) {Turn it};%
  \node[draw=\fc, line width=\fw, rotate=\capAng, inner sep=.45pt, text opacity=0, font=\fcapfont{\fcs}] at (1163.0,733.9) {sideways!};}%
 \end{scope}}%
\tikzset{tagL/.style={ltag, font=\labbf\fontsize{6.4}{7.2}\selectfont, inner xsep=2.6pt, inner ysep=1.7pt}}%
\newcommand{\ttag}[3]{\node[ltag, font=\fontsize{6.4}{7.2}\selectfont, inner xsep=2.6pt, inner ysep=1.6pt]
 at #1 {\labbf #2:\labfont\ #3};}%
\begin{tikzpicture}[x=1cm, y=1cm]
\path[use as bounding box] (0,0) rectangle (17.40,6.32);

\fill[labPanel, rounded corners=6pt] (3.62,3.38) rectangle (11.32,6.30);
\fill[labPanel, rounded corners=6pt] (3.62,.02) rectangle (11.32,3.12);
\fill[labPanel, rounded corners=6pt] (11.62,.02) rectangle (17.40,6.30);
\node[lpill] at (3.76,6.05) {Caption Recovery};
\node[lpill, fill=labGreen] at (3.76,2.87) {Input Preparation};
\node[lpill, fill=labBlue] at (11.76,6.05) {Input and Reference $(X, P^{\mathrm{ref}})$};

\labstrip{.10}{2.70}{2.96}{4.42}
\fplate{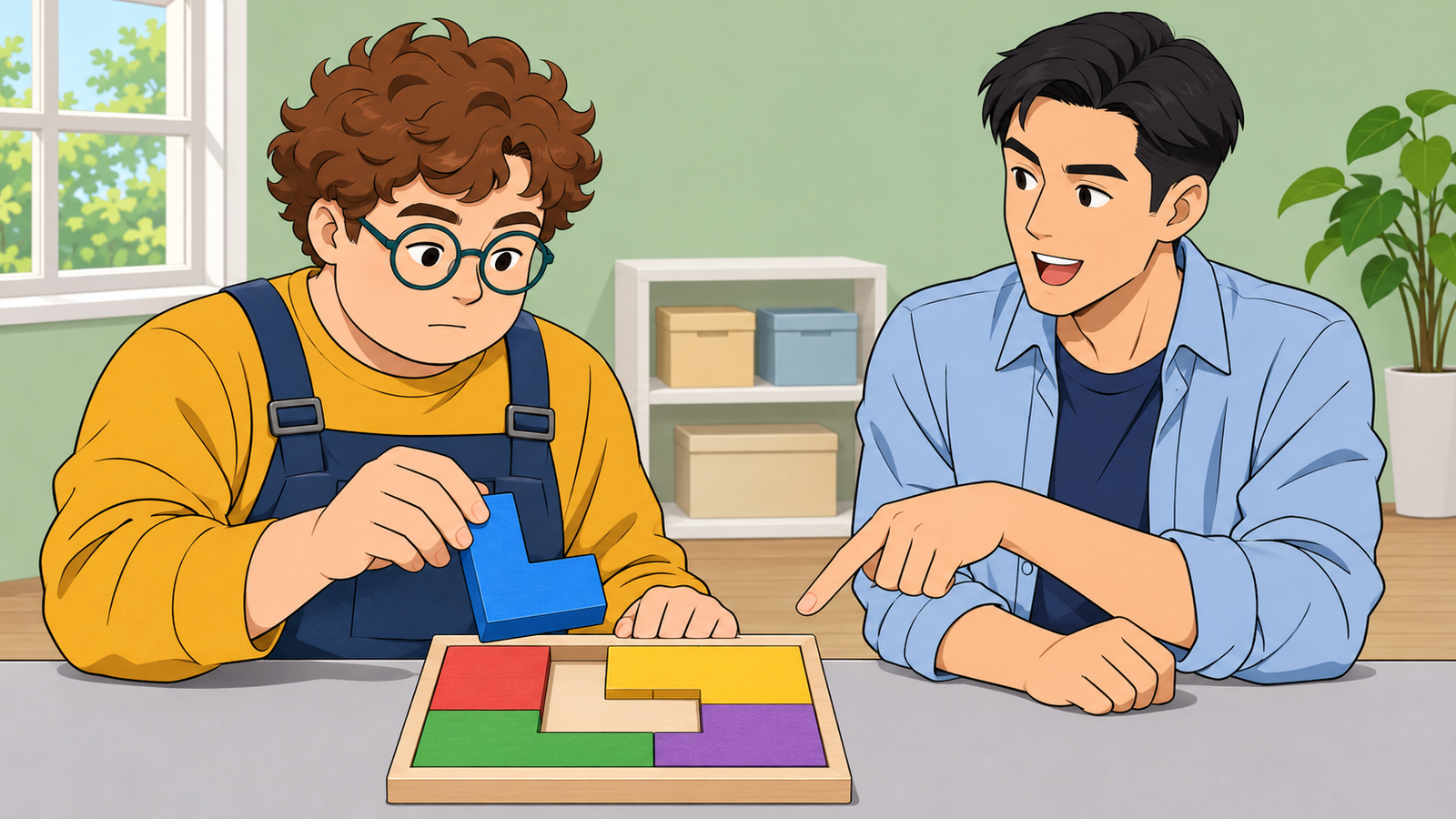}{.23}{2.83}{2.60}
\begin{scope}[canvas={.23}{2.83}{2.60}] \flogo{2.60}\fcaption{2.60}{v} \end{scope}
\node[llabel, text=labBrown] at (1.53,2.48) {Edited Video $V$};
\labwave{.10}{2.96}{.62}{.22}
\node[llabel, text=labBrown] at (1.53,.20) {Audio $A$};

\filldraw[fill=white, draw=labLine, line width=.5pt, rounded corners=3pt] (3.85,4.37) rectangle (5.95,5.61);
\labstrip{3.98}{5.01}{5.82}{5.48}
\foreach \i in {0,...,6}{
 \pgfmathsetmacro{\fx}{4.07+\i*.25}
 \fill[labDark!40] (\fx,5.12) rectangle ++(.22,.25);}
\foreach \i in {2,...,5}{
 \pgfmathsetmacro{\fx}{4.07+\i*.25}
 \fill[capYellow] (\fx+.03,5.16) rectangle ++(.16,.05);}
\fill[labRed, rounded corners=1pt] (4.57,4.75) rectangle (5.54,4.85);
\draw[labRed, line width=.7pt] (4.57,4.68) -- (4.57,4.92);
\node[font=\fontsize{6.4}{7}\selectfont, text=labRed] at (5.06,4.55) {$[t_{\mathrm{on}},t_{\mathrm{off}})$};
\node[llabel] at (4.90,4.13) {Caption Localization};
\ttag{(4.90,3.84)}{VLM}{localize}
\ttag{(4.90,3.56)}{segmentation}{masks}

\fplate{fig2_wide_v1.png}{6.40}{4.40}{2.10}
\begin{scope}[canvas={6.40}{4.40}{2.10}]
 \flogo{2.10}\foboxes{2.10}\fcaption{2.10}{r}
\end{scope}
\node[llabel] at (7.45,4.13) {Wording \& Timing};
\ttag{(7.45,3.84)}{VLM}{read wording}
\ttag{(7.45,3.56)}{OCR}{line boxes}

\filldraw[fill=white, draw=labLine, line width=.5pt, rounded corners=3pt] (8.95,4.37) rectangle (11.09,5.61);
\begin{scope}[rotate around={\capAng:(10.12,5.02)}]
 \foreach \fa in {0,22.5,...,337.5}
  \node[inner sep=0pt, text=capOut, font=\fcapfont{18}] at ($(10.12,5.02)+(\fa:.55pt)$) {Aa};
 \node[inner sep=0pt, font=\fcapfont{18}] at (10.12,5.02) {\textcolor{capWhite}{A}\textcolor{capYellow}{a}};
 \draw[labAccent, line width=.8pt, dash pattern=on 2pt off 1.2pt] (9.66,4.71) rectangle (10.58,5.33);
 \draw[labAccent, line width=.8pt, {Latex[length=1.1mm]}-{Latex[length=1.1mm]}] (9.52,4.71) -- (9.52,5.33);
\end{scope}
\node[font=\fontsize{8}{9}\selectfont, text=labAccent] at (9.28,5.00) {$s$};
\draw[labAccent, line width=.8pt, -{Latex[length=1.1mm]}] ($(10.12,5.02)+(12:.66)$) arc (12:62:.66);
\node[font=\fontsize{8}{9}\selectfont, text=labAccent] at ($(10.12,5.02)+(30:.84)$) {$\alpha$};
\node[anchor=west, inner sep=0pt] at (9.13,4.52) {\labswatch{capWhite}\,\labswatch{capYellow}\,\,\labswatch{capOut}};
\node[llabel] at (10.02,4.13) {Appearance Estimation};
\ttag{(10.02,3.84)}{region fitting}{size, rotation}
\ttag{(10.02,3.56)}{VLM}{colors}

\fplate{fig2_wide_v1.png}{3.85}{1.48}{1.42}
\begin{scope}[canvas={3.85}{1.48}{1.42}] \flogo{1.42}\fcaption{1.42}{m}\fmask{1.42}{labRed}{.55} \end{scope}
\node[lmod, fill=labGray, minimum width=1.60cm, minimum height=.58cm, align=center,
 font=\labbf\fontsize{6.6}{7.4}\selectfont] (inp) at (6.53,1.88)
 {{\fontsize{7.4}{7.4}\selectfont\faEraser}\ Video\\[-.5pt]Inpainting};
\fplate{fig2_wide_v1.png}{7.80}{1.48}{1.42}
\begin{scope}[canvas={7.80}{1.48}{1.42}]
 \clip (0,0) rectangle (1600,900);
 \flogo{1.60}
 \pgfmathsetmacro{\fcs}{150*1.42/1600*28.4528}
 \node[draw=labDark, line width=.6pt, dash pattern=on 1.2pt off .8pt, rotate=\capAng, inner sep=.45pt, text opacity=0, font=\fcapfont{\fcs}] at (1137.0,586.1) {Turn it};
 \node[draw=labDark, line width=.6pt, dash pattern=on 1.2pt off .8pt, rotate=\capAng, inner sep=.45pt, text opacity=0, font=\fcapfont{\fcs}] at (1163.0,733.9) {sideways!};
\end{scope}
\node[llabel] at (6.53,1.37) {Caption Removal};

\filldraw[fill=white, draw=labLine, line width=.5pt, rounded corners=3pt] (3.85,.05) rectangle (11.10,1.20);
\node[anchor=west, inner sep=0pt, font=\labbf\fontsize{6.6}{7.4}\selectfont, text=labInk] at (3.98,1.085) {Speech--Person Association};
\begin{scope}[font=\labbf\fontsize{6}{6.8}\selectfont, text=labDark, inner sep=0pt, anchor=base west]
 \node at (3.98,.79) {Shot};
 \node at (4.66,.79) {Person};
 \node at (5.48,.79) {Transcription};
 \node at (8.30,.79) {Speaker Link};
\end{scope}
\draw[labLine, line width=.4pt] (3.98,.75) -- (10.97,.75);
\draw[labLine, line width=.4pt] (3.98,.4175) -- (10.97,.4175);
\tikzset{ptagS/.style={ptag, font=\labbf\fontsize{6.2}{6.8}\selectfont, inner xsep=1.8pt, inner ysep=1.1pt}}
\fplate{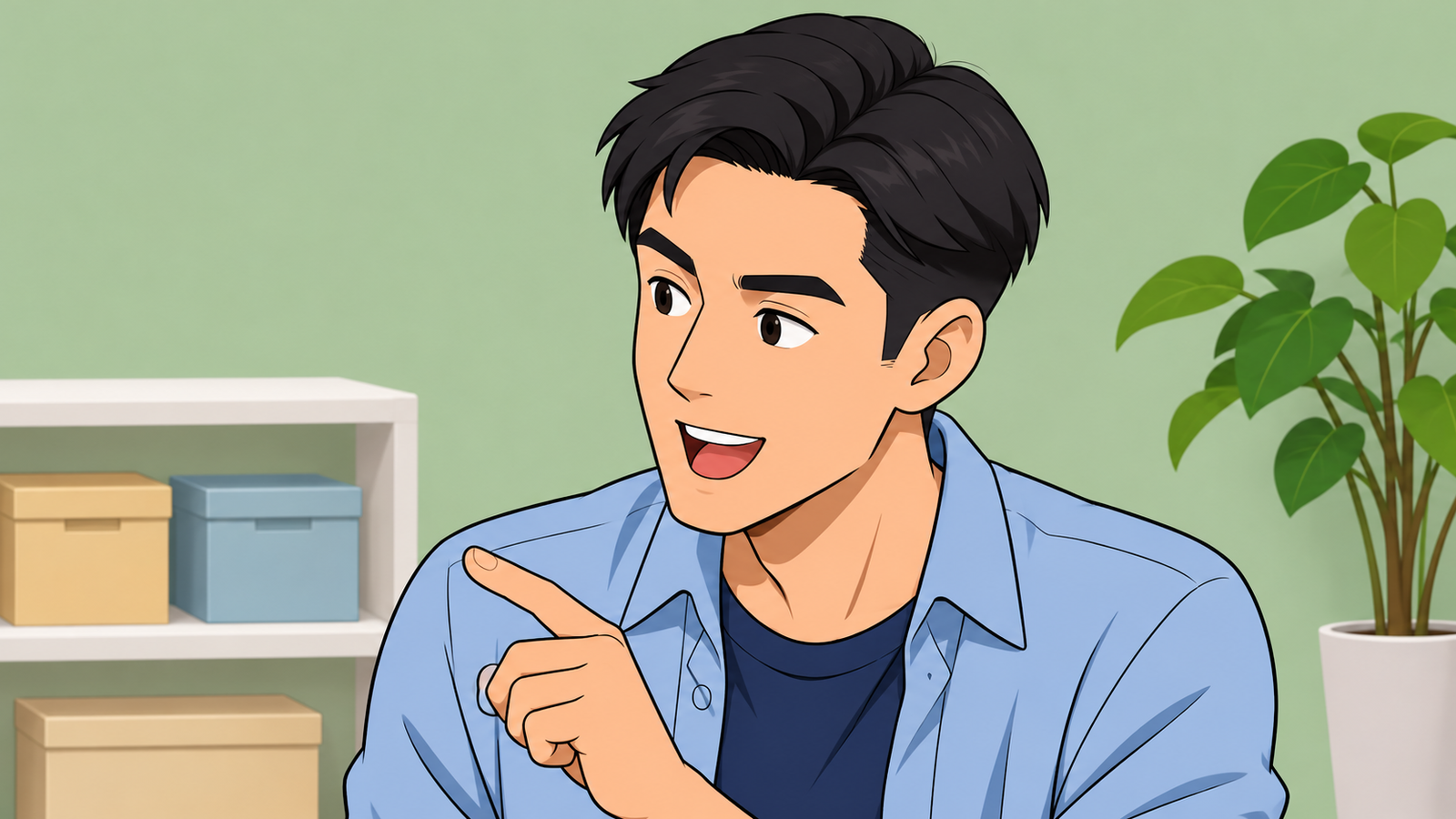}{3.98}{.427}{.58}
\fface{4.78}{.59}{.12}{fig2_p2_speaking_closeup_v1.png}{641}{8}{1169}{611}{labInk}
\node[ptagS] at (5.07,.59) {P2};
\node[anchor=west, inner sep=0pt, font=\labfont\fontsize{6}{6.8}\selectfont, text=labDark] at (5.48,.59) {1.4--4.2 s};
\node[anchor=west, inner sep=0pt, font=\labfont\itshape\fontsize{6.6}{7.4}\selectfont, text=labInk] at (6.40,.59) {``Try it sideways.''};
\node[anchor=west, inner sep=0pt, font=\labbf\fontsize{6.4}{7.2}\selectfont, text=labInk] at (8.30,.59) {active speaker};
\node[anchor=east, inner sep=0pt, font=\labfont\fontsize{6}{6.8}\selectfont, text=labDark] at (10.98,.59) {lip sync};
\fplate{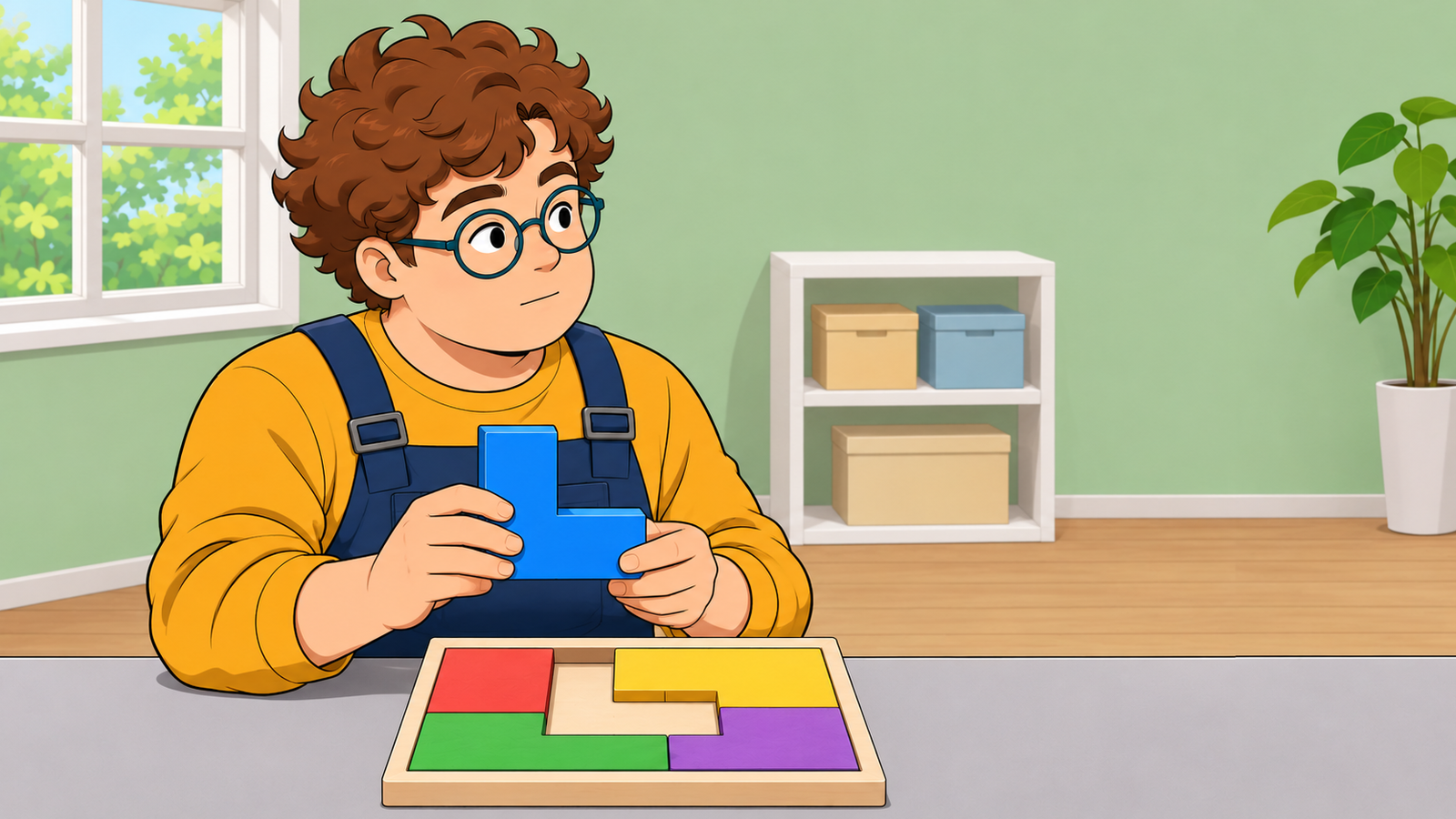}{3.98}{.082}{.58}
\fface{4.78}{.245}{.12}{fig2_p2_speaking_closeup_v1.png}{641}{8}{1169}{611}{labInk}
\node[ptagS] at (5.07,.245) {P2};
\node[anchor=west, inner sep=0pt, font=\labfont\fontsize{6}{6.8}\selectfont, text=labDark] at (5.48,.245) {5.0--6.3 s};
\node[anchor=west, inner sep=0pt, font=\labfont\itshape\fontsize{6.6}{7.4}\selectfont, text=labInk] at (6.40,.245) {``A bit more. Yes!''};
\node[anchor=west, inner sep=0pt, font=\labbf\fontsize{6.4}{7.2}\selectfont, text=labInk] at (8.30,.245) {voice similarity};
\node[anchor=east, inner sep=0pt, font=\labfont\fontsize{6}{6.8}\selectfont, text=labDark] at (10.98,.245) {off screen};

\labdoc{11.85}{3.20}{17.17}{5.50}
\node[anchor=west, font=\labbf\fontsize{7.6}{9}\selectfont, text=labInk] at (12.00,5.22) {Reference Program $P^{\mathrm{ref}}$};
\foreach \y/\k/\v in {4.86/Wording/{\textcolor{labRed}{\itshape ``Turn it sideways!''}},
                      4.54/{Display Time}/{$[t_{\mathrm{on}},t_{\mathrm{off}})$},
                      4.22/Position/{$(x,y)$},
                      3.90/{Size\,$\cdot$\,Rotation}/{$s,\ \alpha$},
                      3.58/Color/{\labswatch{capWhite}\,\labswatch{capYellow}\ fill, \labswatch{capOut}\ outline}}{
 \node[anchor=west, inner sep=0pt, font=\labfont\fontsize{7}{8.2}\selectfont] at (12.05,\y)
  {\textbullet\enspace\labbf \k:\labfont\enspace\v};}
\draw[labLine, line width=.6pt, -{Triangle[length=1.2mm,width=1.2mm]}] (15.55,3.40) -- (17.00,3.40);
\draw[labLine, line width=.6pt, -{Triangle[length=1.2mm,width=1.2mm]}] (15.55,3.40) -- (15.55,4.55);
\draw[labAccent, line width=.9pt, dash pattern=on 2pt off 1.2pt, rotate around={\capAng:(16.30,3.95)}] (15.80,3.77) rectangle (16.80,4.13);
\fill[labRed] (16.30,3.95) circle (1.5pt);
\node[font=\fontsize{6.2}{7}\selectfont, text=labRed, anchor=south] at (16.30,4.24) {$(x,y)$};
\labstrip{11.85}{.785}{13.91}{2.055}
\fplate{fig2_wide_v1.png}{11.98}{.915}{1.80}
\begin{scope}[canvas={11.98}{.915}{1.80}] \flogo{1.80} \end{scope}
\node[llabel, text=labBrown] at (12.88,.55) {Input $X$};
\node[lnote, text=labInk, font=\fontsize{6.8}{7.5}\selectfont] at (12.88,.22) {$(\widetilde V, A, U, H)$};
\node[lmod, fill=labGray, minimum width=.62cm, minimum height=.52cm, font=\fontsize{9}{10}\selectfont] (rt) at (14.51,1.42) {$\mathcal R$};
\node[lnote, font=\labbf\fontsize{6.6}{7.4}\selectfont, text=labDark] at (14.51,.94) {Renderer};
\labstrip{15.11}{.785}{17.17}{2.055}
\fplate{fig2_wide_v1.png}{15.24}{.915}{1.80}
\begin{scope}[canvas={15.24}{.915}{1.80}] \flogo{1.80}\fcaption{1.80}{y} \end{scope}
\node[llabel] at (16.14,.55) {Rendered Reference};
\node[lnote, text=labInk, font=\fontsize{6.8}{7.5}\selectfont] at (16.14,.22) {$Y^{\mathrm{ref}}$};

\draw[line width=2.6pt, draw=labArrow, rounded corners=3pt] (2.96,3.56) -- (3.24,3.56) -- (3.24,2.16);
\draw[lflow, rounded corners=3pt] (3.24,3.56) -- (3.24,4.99) -- (3.70,4.99);
\draw[lflow, rounded corners=3pt] (3.24,2.10) -- (3.24,1.88) -- (3.80,1.88);
\draw[lflow] (2.96,.62) -- (3.80,.62);
\draw[larrow] (6.00,4.99) -- (6.34,4.99);
\draw[larrow] (8.53,4.99) -- (8.89,4.99);
\draw[larrow] (11.32,4.99) -- (11.83,4.99);
\draw[larrow] (5.29,1.88) -- (inp.west);
\draw[larrow] (inp.east) -- (7.78,1.88);
\draw[larrow] (9.24,1.88) -- (11.83,1.88);
\node[font=\fontsize{7}{8}\selectfont, anchor=south] at (10.55,1.90) {$\widetilde V$};
\draw[larrow, rounded corners=3pt] (11.12,.59) -- (11.40,.59) -- (11.40,1.40) -- (11.83,1.40);
\node[font=\fontsize{6.6}{7.4}\selectfont, anchor=east] at (11.35,1.40) {$U,H$};
\draw[larrow] (13.91,1.42) -- (rt.west);
\draw[larrow] (14.51,3.20) -- (rt.north);
\draw[larrow] (rt.east) -- (15.09,1.42);
\draw[ldash, draw=labRed, rounded corners=2pt] (5.95,4.55) -- (6.20,4.55) -- (6.20,3.25) -- (6.45,3.25) -- (6.45,2.57) -- (4.56,2.57) -- (4.56,2.32);
\fill[labInk] (6.57,2.60) rectangle (7.47,3.08);
\begin{scope}
 \clip (6.57,2.60) rectangle (7.47,3.08);
 \begin{scope}[canvas={5.8029}{2.6061}{1.6744}] \fmask{1.6744}{labRed}{1} \end{scope}
\end{scope}
\node[lnote, anchor=west, text=labRed, font=\labbf\fontsize{6.6}{7.4}\selectfont] at (7.55,2.84) {caption masks};
\end{tikzpicture}%
\endgroup%

%% file: sections/04_learning.tex
\section{Learning Editorial Decisions}
\label{sec:model}
\begin{figure}[t]
 \centering
 \resizebox{\columnwidth}{!}{\input{figures/mllm_training_v12}}
 \caption{\textbf{Two-stage caption learning and execution.}
 One MLLM with a frozen backbone (\faSnowflake) runs twice with separate
 trainable adapters (\faFire).
 Stage~1 predicts the content program $\widehat P_{\mathrm{cont}}$ (wording,
 display times, line grouping) from $X$.
 Stage~2 reads $X$ and $\widehat P_{\mathrm{cont}}$ (thick arrow) and
 predicts $\widehat P_{\mathrm{appr}}$ (position and color per line; size and
 rotation per text group).
 $\mathcal R$ draws the combined program $\widehat P$ on $\widetilde V$.
 Each adapter is trained by supervised fine-tuning on its fields of
 $P^{\mathrm{ref}}$, with Stage~2 reading $P^{\mathrm{ref}}_{\mathrm{cont}}$
 during training.}
 \label{fig:mllm_training}
\end{figure}
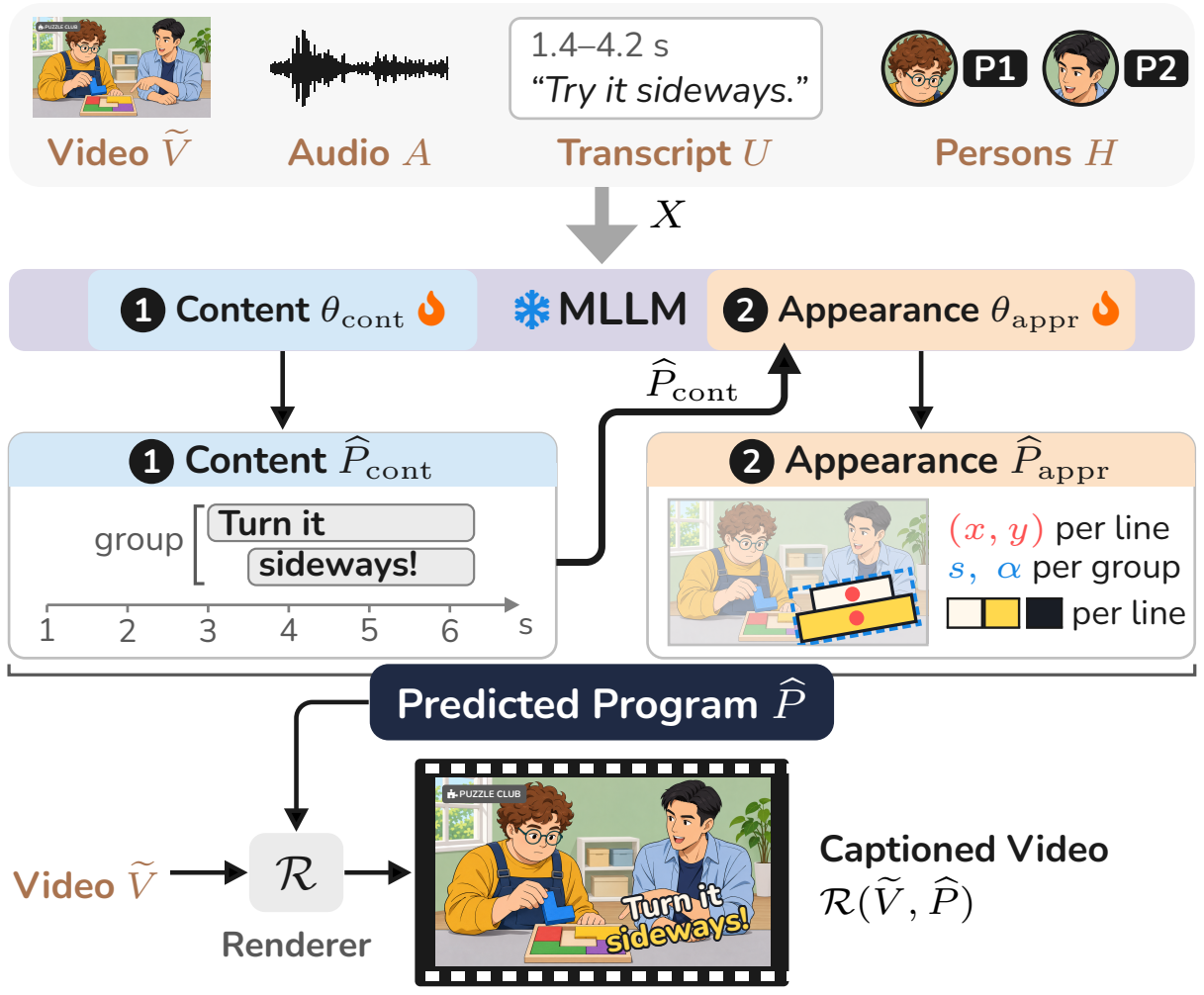

The reconstructed examples in \cref{sec:data} allow us to learn editorial
decisions as executable caption programs.
\Cref{fig:mllm_training} summarizes the learning and execution framework.
We first organize video, audio, transcripts, and person information into a
shared scene context (\cref{sec:context}).
An audiovisual multimodal large language model (MLLM) then learns what to
display and when, followed by how those captions should appear on screen
(\cref{sec:prediction}).
The resulting program is rendered on the input video, keeping the caption
track editable without regenerating the footage.

\subsection{Multimodal Scene Context}
\label{sec:context}
The input $X=(\widetilde V,A,U,H)$ consists of the \captionremoved{} video
$\widetilde V$, its synchronized audio $A$, the timestamped transcript $U$,
and the person information $H$ constructed in \cref{sec:pairs}.
Video provides the visible scene, while audio supplies the corresponding
speech and other sounds.
The transcript makes utterance wording and timing explicit.
Person identifiers connect utterances to face examples and observed screen
positions, relating what is said to who appears in the scene.

The inputs share a clip-relative timeline, allowing an utterance to be
considered alongside the corresponding visual scene.
Video frames are sampled uniformly, rather than selected from reference
caption intervals.
The recovered captions and their localization regions are not supplied as
prediction inputs.
The MLLM receives these inputs with an instruction to produce the caption
program defined in \cref{sec:task}.

\subsection{Two-Stage Caption Learning}
\label{sec:prediction}
To preserve the model's wording and timing decisions while learning
presentation, we train the content and appearance predictors separately.
The appearance stage styles a supplied caption track without updating the
content predictor.

\noindent\textbf{Caption program construction.}
The first stage predicts the entire clip's content program
$\widehat P_{\mathrm{cont}}$, specifying caption wording, display intervals,
and line grouping.
Given this complete track and the scene context, the second stage predicts
$\widehat P_{\mathrm{appr}}$: position and color for each line, and
size and rotation for each text group, following \cref{sec:task}.
The two stages predict
\begin{equation}
 \widehat P_{\mathrm{cont}}=f_{\theta_{\mathrm{cont}}}(X),\qquad
 \widehat P_{\mathrm{appr}}=f_{\theta_{\mathrm{appr}}}(X,\widehat P_{\mathrm{cont}}),
 \label{eq:two_stage}
\end{equation}
where $f$ is the MLLM with stage-specific adapter parameters
$\theta_{\mathrm{cont}}$ for content and timing, and
$\theta_{\mathrm{appr}}$ for visual appearance.
Assigning the visual parameters in $\widehat P_{\mathrm{appr}}$ to the
corresponding lines and text groups in $\widehat P_{\mathrm{cont}}$ completes
$\widehat P$ without changing its wording, timing, or grouping.

\noindent\textbf{Stage-specific supervision.}
Each reconstructed program $P^{\mathrm{ref}}$ supplies the corresponding
content fields $P^{\mathrm{ref}}_{\mathrm{cont}}$ and appearance fields
$P^{\mathrm{ref}}_{\mathrm{appr}}$.
We train separate low-rank adapters~\cite{hu2022lora} on the same frozen
pretrained backbone using supervised fine-tuning (SFT).
The content adapter learns $X\mapsto P^{\mathrm{ref}}_{\mathrm{cont}}$;
the appearance adapter learns
$(X,P^{\mathrm{ref}}_{\mathrm{cont}})\mapsto
P^{\mathrm{ref}}_{\mathrm{appr}}$ without updating the content adapter.
Both adapters minimize token-level cross-entropy on their respective
reference programs; the renderer is not part of the optimization.
At inference, appearance prediction uses
$\widehat P_{\mathrm{cont}}$, not the reference track.

\noindent\textbf{Program execution.}
Schema-constrained decoding~\cite{dong2025xgrammar} enforces the program
structure, while validation checks display intervals, valid coordinates, and
preservation of the content track.
The same renderer $\mathcal R$ used in \cref{sec:pairs} draws the predicted
program $\widehat P$ on $\widetilde V$.
Thus, the learned model chooses the captions and their presentation, while
rendering executes those choices deterministically.
Wording, timing, and appearance remain individually editable.

%% file: figures/mllm_training_v12.tex
\begingroup%
\definecolor{capWhite}{HTML}{FFF8EC}%
\definecolor{capYellow}{HTML}{FFD84D}%
\definecolor{capOut}{HTML}{191D25}%
\definecolor{mllmLav}{HTML}{D8D4E6}%
\definecolor{stageA}{HTML}{D4E8F7}%
\definecolor{stageB}{HTML}{FCE1C6}%
\definecolor{progFill}{HTML}{1F2A44}%
\tikzset{canvas/.style n args={3}{shift={(#1,{#2+#3*0.5625})},
  x={({#3*1cm/1600},0)}, y={(0,{-#3*1cm/1600})}},
  ptag/.style={rectangle, rounded corners=1.6pt, fill=labInk, text=white,
    font=\labbf\fontsize{6.4}{7}\selectfont, inner xsep=2pt, inner ysep=1.2pt},
  sftag/.style={rectangle, rounded corners=2pt, draw=labDark, line width=.5pt,
    dash pattern=on 1.6pt off 1pt, fill=white, text=labDark,
    font=\labfont\fontsize{6.2}{7}\selectfont, inner xsep=2.4pt, inner ysep=1.5pt},
  chip/.style={rectangle, rounded corners=2.5pt, draw=none,
    font=\labbf\fontsize{6.8}{7.6}\selectfont, text=labInk, inner xsep=3pt,
    minimum height=.40cm},
  stag/.style={ltag, font=\fontsize{6.4}{7.2}\selectfont, inner xsep=2.6pt, inner ysep=1.6pt},
  dlabel/.style={font=\labbf\fontsize{7}{8}\selectfont, text=labBrown, inner sep=0pt, anchor=base}}%
\newcommand{\sbadge}[1]{\tikz[baseline=-.62ex]\node[circle, fill=labInk, text=white, inner sep=0pt,
 minimum size=8.4pt, font=\labbf\fontsize{6.2}{6.2}\selectfont] {#1};}%
\newcommand{\fireicon}{{\fontsize{6.6}{7}\selectfont\textcolor{orange!85!red}{\faFire}}}%
\newcommand{\fplate}[4]{%
 \node[anchor=south west, inner sep=0pt] at (#2,#3)%
  {\includegraphics[width=#4cm]{figures/assets/#1}};}%
\newcommand{\fcapfont}[1]{\fontfamily{Nunito-TLF}\fontseries{eb}\selectfont\fontsize{#1pt}{#1pt}\selectfont}%
\def\capAng{10}%
\newcommand{\fcaption}[1]{%
 \pgfmathsetmacro{\fcs}{150*#1/1600*28.4528}%
 \pgfmathsetmacro{\fcr}{max(\fcs/18,0.22)}%
 \foreach \fa in {0,22.5,...,337.5}{%
  \node[inner sep=0pt, rotate=\capAng, text=capOut, font=\fcapfont{\fcs}] at ($(1137.0,586.1)+(\fa:\fcr pt)$) {Turn it};%
  \node[inner sep=0pt, rotate=\capAng, text=capOut, font=\fcapfont{\fcs}] at ($(1163.0,733.9)+(\fa:\fcr pt)$) {sideways!};}%
 \node[inner sep=0pt, rotate=\capAng, text=capWhite, font=\fcapfont{\fcs}] at (1137.0,586.1) {Turn it};%
 \node[inner sep=0pt, rotate=\capAng, text=capYellow, font=\fcapfont{\fcs}] at (1163.0,733.9) {sideways!};}%
\newcommand{\flogo}[1]{%
 \pgfmathsetmacro{\fls}{44*#1/1600*28.4528}%
 \fill[labDark, rounded corners=.6pt] (36,30) rectangle (440,118);%
 \node[inner sep=0pt, text=white, font=\labbf\fontsize{\fls pt}{\fls pt}\selectfont]
  at (238,75) {\faPuzzlePiece\,PUZZLE CLUB};}%
\newcommand{\fface}[9]{%
 \pgfmathsetmacro{\fk}{2*#3/max(#7-#5,#8-#6)}%
 \begin{scope}
  \clip (#1,#2) circle (#3);
  \node[anchor=north west, inner sep=0pt]
   at ({#1-\fk*(#5+#7)/2},{#2+\fk*(#6+#8)/2})
   {\pgfmathsetmacro{\fiw}{\fk*1600}\includegraphics[width=\fiw cm]{figures/assets/#4}};
 \end{scope}
 \draw[#9, line width=.7pt] (#1,#2) circle (#3);}%
\begin{tikzpicture}[x=1cm, y=1cm]
\path[use as bounding box] (0,.61) rectangle (8.20,7.15);

\fill[labPanel, rounded corners=6pt] (.30,5.92) rectangle (8.10,7.13);
\fplate{fig2_wide_v1.png}{.45}{6.37}{1.17}
\begin{scope}[canvas={.45}{6.37}{1.17}] \flogo{1.17} \end{scope}
\node[dlabel] at (1.035,6.06) {Video $\widetilde V$};
\labwave{2.023}{3.193}{6.70}{.26}
\node[dlabel] at (2.608,6.06) {Audio $A$};
\filldraw[fill=white, draw=labLine, line width=.5pt, rounded corners=2pt] (3.596,6.37) rectangle (5.646,7.03);
\node[anchor=west, inner sep=0pt, font=\labfont\fontsize{6.4}{7.2}\selectfont, text=labDark] at (3.716,6.86) {1.4--4.2 s};
\node[anchor=west, inner sep=0pt, font=\labfont\itshape\fontsize{6.8}{7.6}\selectfont, text=labInk] at (3.716,6.54) {``Try it sideways.''};
\node[dlabel] at (4.621,6.06) {Transcript $U$};
\fface{6.289}{6.70}{.24}{fig2_wide_v1.png}{288}{13}{670}{432}{labInk}
\node[ptag, anchor=west] at (6.569,6.70) {P1};
\fface{7.349}{6.70}{.24}{fig2_wide_v1.png}{1062}{6}{1386}{378}{labInk}
\node[ptag, anchor=west] at (7.629,6.70) {P2};
\node[dlabel] at (6.999,6.06) {Persons $H$};

\fill[mllmLav, rounded corners=3pt] (.30,4.84) rectangle (8.10,5.38);
\node[chip, fill=stageA, minimum width=2.56cm] at (2.10,5.11) {\sbadge{1}\ Content $\theta_{\mathrm{cont}}$\ \fireicon};
\node[chip, fill=stageB, minimum width=2.56cm] at (6.30,5.11) {\sbadge{2}\ Appearance $\theta_{\mathrm{appr}}$\ \fireicon};
\node[inner sep=0pt, font=\labbf\fontsize{8.6}{9.6}\selectfont, text=labInk] at (4.20,5.11)
 {{\fontsize{7.4}{8}\selectfont\textcolor{labAccent}{\faSnowflake}}\,MLLM};

\filldraw[fill=white, draw=labLine, line width=.5pt, rounded corners=3pt] (.30,2.82) rectangle (3.90,4.30);
\fill[stageA, rounded corners=3pt] (.30,3.95) rectangle (3.90,4.30);
\fill[stageA] (.30,3.95) rectangle (3.90,4.10);
\node[font=\labbf\fontsize{7.2}{8}\selectfont, text=labInk, inner sep=0pt] at (2.10,4.125) {\sbadge{1}\ Content $\widehat P_{\mathrm{cont}}$};
\fill[labGray, draw=labMid, line width=.4pt, rounded corners=1.5pt] (1.61,3.59) rectangle (3.359,3.83);
\node[anchor=west, inner sep=0pt, font=\labbf\fontsize{6.6}{7.4}\selectfont, text=labInk] at (1.67,3.71) {Turn it};
\fill[labGray, draw=labMid, line width=.4pt, rounded corners=1.5pt] (1.875,3.30) rectangle (3.359,3.54);
\node[anchor=west, inner sep=0pt, font=\labbf\fontsize{6.6}{7.4}\selectfont, text=labInk] at (1.935,3.42) {sideways!};
\draw[labDark, line width=.6pt] (1.585,3.31) -- (1.525,3.31) -- (1.525,3.82) -- (1.585,3.82);
\node[anchor=east, inner sep=0pt, font=\labfont\fontsize{6.4}{7.2}\selectfont, text=labDark] at (1.46,3.565) {group};
\draw[labMid, line width=.5pt, -{Triangle[length=1mm,width=1mm]}] (.55,3.17) -- (3.66,3.17);
\foreach \t in {1,...,6}{
 \pgfmathsetmacro{\tx}{.55+(\t-1)*.53}
 \draw[labMid, line width=.5pt] (\tx,3.17) -- (\tx,3.12);
 \node[anchor=north, inner sep=0pt, font=\labfont\fontsize{6}{6.6}\selectfont, text=labDark] at (\tx,3.09) {\t};}
\node[anchor=north, inner sep=0pt, font=\labfont\fontsize{6}{6.6}\selectfont, text=labDark] at (3.70,3.09) {s};
\filldraw[fill=white, draw=labLine, line width=.5pt, rounded corners=3pt] (4.50,2.82) rectangle (8.10,4.30);
\fill[stageB, rounded corners=3pt] (4.50,3.95) rectangle (8.10,4.30);
\fill[stageB] (4.50,3.95) rectangle (8.10,4.10);
\node[font=\labbf\fontsize{7.2}{8}\selectfont, text=labInk, inner sep=0pt] at (6.30,4.125) {\sbadge{2}\ Appearance $\widehat P_{\mathrm{appr}}$};
\fplate{fig2_wide_v1.png}{4.64}{2.907}{1.70}
\fill[white, opacity=.55] (4.64,2.907) rectangle (6.34,3.863);
\draw[labLine, line width=.5pt] (4.64,2.907) rectangle (6.34,3.863);
\begin{scope}[canvas={4.64}{2.907}{1.70}]
 \clip (0,0) rectangle (1600,900);
 \pgfmathsetmacro{\fcs}{150*1.70/1600*28.4528}
 \draw[labAccent, line width=.75pt, dash pattern=on 1.6pt off .9pt, rotate around={\capAng:(1150,660)}] (772,494) rectangle (1528,839);
 \node[draw=capOut, fill=capWhite, line width=.6pt, rotate=\capAng, inner sep=.45pt, text opacity=0, font=\fcapfont{\fcs}] at (1137.0,586.1) {Turn it};
 \node[draw=capOut, fill=capYellow, line width=.6pt, rotate=\capAng, inner sep=.45pt, text opacity=0, font=\fcapfont{\fcs}] at (1163.0,733.9) {sideways!};
 \fill[labRed] (1137.0,586.1) circle (1.4pt);
 \fill[labRed] (1163.0,733.9) circle (1.4pt);
\end{scope}
\begin{scope}[font=\labfont\fontsize{6.4}{7.2}\selectfont, text=labInk, inner sep=0pt, anchor=west]
 \node at (6.46,3.66) {\textcolor{labRed}{$(x,y)$} per line};
 \node at (6.46,3.385) {\textcolor{labAccent}{$s,\ \alpha$} per group};
 \node at (6.46,3.11) {\labswatch{capWhite}\labswatch{capYellow}\,\labswatch{capOut}\ per line};
\end{scope}
\draw[labDark, line width=.6pt] (.30,2.78) -- (.30,2.71) -- (8.10,2.71) -- (8.10,2.78);
\node[lpill, anchor=center, fill=progFill, text=white, font=\labbf\fontsize{7.8}{8.8}\selectfont] (prog) at (4.20,2.53) {Predicted Program $\widehat P$};

\node[dlabel, anchor=east] at (1.30,1.36) {Video $\widetilde V$};
\node[lmod, fill=labGray, minimum width=.62cm, minimum height=.52cm, font=\fontsize{9}{10}\selectfont] (rt) at (2.19,1.409) {$\mathcal R$};
\node[lnote, font=\labbf\fontsize{6.6}{7.4}\selectfont, text=labDark] at (2.19,.94) {Renderer};
\labstrip{2.97}{.66}{5.43}{2.1575}
\fplate{fig2_wide_v1.png}{3.10}{.79}{2.20}
\begin{scope}[canvas={3.10}{.79}{2.20}] \flogo{2.20}\fcaption{2.20} \end{scope}
\node[dlabel, anchor=base west, text=labInk] at (5.62,1.48) {Captioned Video};
\node[font=\fontsize{7}{8}\selectfont, inner sep=0pt, anchor=base west] at (5.62,1.14) {$\mathcal R(\widetilde V,\widehat P)$};

\draw[lflow] (4.20,5.92) -- (4.20,5.41);
\node[anchor=west, inner sep=0pt, font=\fontsize{7.4}{8}\selectfont] at (4.50,5.74) {$X$};
\draw[larrow] (2.10,4.84) -- (2.10,4.32);
\draw[larrow] (6.30,4.84) -- (6.30,4.32);
\draw[larrow, line width=1.3pt, -{Triangle[length=2.1mm,width=2.1mm]}, rounded corners=3pt]
 (3.90,3.45) -- (4.20,3.45) -- (4.20,4.44) -- (5.40,4.44) -- (5.40,4.90);
\node[anchor=south, inner sep=0pt, font=\fontsize{7}{8}\selectfont] at (4.80,4.505) {$\widehat P_{\mathrm{cont}}$};
\draw[larrow, rounded corners=3pt] (prog.west) -- (2.19,2.53) -- (rt.north);
\draw[larrow] (1.36,1.409) -- (rt.west);
\draw[larrow] (rt.east) -- (2.95,1.409);
\end{tikzpicture}%
\endgroup%

%% file: sections/06_experiments.tex
\section{Experiments}
\label{sec:experiments}
\input{tables/main_caption_comparison}
We evaluate caption editing through three questions: how well models choose
caption content and timing, whether they predict caption layout and styling,
and which training and input choices contribute to these capabilities.

\subsection{Experimental Settings}
\label{sec:experimental_settings}
\noindent\textbf{Datasets.}
In Asian unscripted entertainment videos, on-screen captions convey
speech and add editorial emphasis and
commentary~\cite{lee2016telops,sasamoto2017telop}.
We select Korean \emph{Mini Pinggyego} and Japanese \emph{Tokai On Air}
as examples of this editing practice, evaluating it across two languages
and distinct show-specific presentation styles.\footnote{Source channels: DdeunDdeun and Tokai On Air, respectively.}
We construct caption-removed inputs and executable references using
\cref{sec:data}. Each show has episode-disjoint training and evaluation
splits, with 252/30 clips for Mini Pinggyego and 256/30 for Tokai On Air.
Models are trained separately for each show.

\noindent\textbf{Implementation details.}
LED uses Qwen3-Omni-30B-A3B-Instruct~\cite{xu2025qwen3omni}
with the multimodal inputs in \cref{sec:context}. Each 30-second clip supplies
300 uniformly sampled frames at 10\,fps and its synchronized audio.
We train separate rank-16 LoRA adapters~\cite{hu2022lora} with scale 32 for
content and appearance, keeping the pretrained backbone frozen.
Both stages use AdamW~\cite{loshchilov2019adamw} with a constant learning rate of $10^{-5}$, zero
weight decay, and an effective batch size of four clips on four H100 GPUs
in BF16 precision.
Each stage is trained for 16 epochs on the Korean data and eight on the Japanese data.
Inference uses schema-constrained decoding~\cite{dong2025xgrammar}, with
limits of 5,120 content and 8,192 appearance tokens; programs are rendered
as in \cref{sec:prediction}.

\noindent\textbf{Baselines.}
Existing systems address different parts of on-screen caption editing.
We therefore compare three complementary approaches, adapting their input
and output interfaces to the task rather than requiring an unmodified
system to emit our program format.
\textbf{Speech transcription} uses MOSS~\cite{yu2026moss} and Whisper
large-v3~\cite{radford2023whisper,openai2023whisperv3}. Their utterances and timestamps provide
a strong content/time baseline because dialogue supplies much of the
caption content; appearance is not predicted and is marked --.
\textbf{Zero-shot caption generation} uses Qwen3-Omni~\cite{xu2025qwen3omni}
and MiniCPM-o 4.5~\cite{cui2026minicpmo}, testing whether pretrained
audiovisual understanding and task instructions suffice without caption
supervision. Qwen3-Omni also controls for our choice of backbone.
\textbf{Agent-based video editing} compares UniVA~\cite{liang2025univa}
and ExpressEdit~\cite{tilekbay2024expressedit}, both adapted with Qwen3-Omni.
UniVA combines planning with caption-editing tools and preview feedback.
For ExpressEdit, Qwen3-Omni first proposes caption-editing requests from
the audiovisual inputs and context; the released instruction-to-edit
pipeline converts these requests into timed text overlays, using Qwen3-Omni
as its language backend. These baselines test whether planning and editing
tools can recover caption decisions without task-specific training.
We also evaluated open-weight instruction-based video editors, Kiwi-Edit~\cite{lin2026kiwiedit}
and Lucy Edit 1.1 Dev~\cite{decart2025lucyedit,decart2025lucy11}, with the
same inputs and a caption-editing request. Their OCR-extracted caption
tracks scored below 0.3 \sodallm{} on both shows, and visual inspection
found few legible new captions; we exclude them from the quantitative
comparison. All comparisons use the same evaluation clips and references;
reference captions are withheld from generation.

\noindent\textbf{Evaluation metrics.}
We evaluate caption content and timing using SODA's temporal matching and
F-measure aggregation~\cite{fujita2020soda}, with semantic correspondence
assessed by a frozen Qwen3.8-27B judge~\cite{qwen2026qwen38} using text only.
This combines SODA's alignment framework
with established LLM-based text evaluation~\cite{liu2023geval}.
SodaM~\cite{yao2026timechatcaptioner} combines them similarly and agrees with
human preferences. Our variant, \sodallm{}, keeps one-to-one matching instead
of merging segments to evaluate each display decision.

Each caption unit consists of a text group's wording and a continuous
display interval. For $m$ predicted and $n$ reference units, with $m+n>0$,
the clip score is
\begin{equation}
 S_{\mathrm{rel}}=\frac{2}{m+n}
 \max\nolimits_M
 \sum\nolimits_{(a,b)\in M}q_{ab}\,\mathrm{tIoU}_{ab},
 \label{eq:sodallm}
\end{equation}
where $q_{ab}\in[0,1]$ is the LLM-assessed semantic correspondence between
prediction $a$ and reference $b$, and $\mathrm{tIoU}_{ab}$ is the intersection
over union of their display intervals. The maximum is taken over
order-preserving one-to-one matchings $M$. Time-F1 isolates timing by setting
$q_{ab}=1$ and recomputing the matching. Both scores average over clips
on a 0--100 scale; invalid outputs count as zero.

For layout and styling, Spatial IoU measures oriented text-region
overlap~\cite{karatzas2015robust}, jointly reflecting position, extent,
and rotation. Text-region IoU is sensitive to small spatial shifts; we
therefore also report position and size errors separately, normalized by
the screen diagonal and reference font size, respectively. Color
$\Delta E_{00}$ measures perceptual fill-color difference using
CIEDE2000~\cite{sharma2005ciede2000}. Appearance is evaluated on captions
matched by wording and timing, without using appearance to establish
correspondence.

Raters fluent in the source language compare our output with a baseline or
reference output for the same clip, choosing the better one or a tie for context,
timing, presentation, and overall preference. Method identities are hidden,
and sides and order are randomized.

\input{tables/caption_design_ablation}
\input{tables/editorial_human_comparison}
\input{figures/caption_results_v3}

\subsection{Experimental Results and Analyses}
\label{sec:main_evaluation}
\noindent\textbf{How well do models predict caption content and timing?}
LED achieves the highest \sodallm{} and Time-F1 on both shows
(\cref{tab:main_caption_comparison}). Its clear margin over MOSS is telling,
because the MOSS transcript is itself an input to our model: learning changes
which utterances appear and when, rather than displaying speech as spoken.
Zero-shot MLLMs fall far below transcription, and editing agents improve over
their zero-shot backbone but still trail transcription. Here,
pretraining and tools do not replace caption supervision.

\Cref{fig:caption_results} shows what these decisions look like. When a
participant asks about vacation plans (second row), our model captions the
question beside the speaker, as the editor did, while both baselines caption another remark in small type at the top of the
frame. In the Disney scene (fourth row), it
drops fillers such as ``So, yes,'' and adopts the editor's large orange style.
It also writes captions that no one says: like the editor's
``((LOADING.....)),'' it marks a pause with ``(Thinking),'' and where the
zero-shot MLLM describes a close-up of hands as ``Starting a thumb game,'' it
comments on the mood with ``Feeling nervous,'' as the editor does. A
transcript can supply neither kind of commentary.

\noindent\textbf{Can models predict caption layout and styling?}
Correct wording does not determine where a caption appears, how large it is,
or which colors it uses. On matched captions, LED obtains the
highest Spatial IoU by a wide margin and the lowest position, size, and color
errors on both shows (\cref{tab:main_caption_comparison}). In
\cref{fig:caption_results}, baseline captions sit at the top of the frame,
whereas ours move toward the relevant person
or action and mostly overlap the reference. Appearance is thus learnable from
edits once wording and timing are fixed.

\noindent\textbf{Do viewers prefer the predicted captions?}
In a user study (\cref{tab:editorial_human}), raters prefer our captions
overall to every baseline in both languages. Even against the editors' own
captions, they rate ours as good or better in 59\% of overall comparisons in
both languages, suggesting that captions departing from the reference are often
valid alternatives, not errors.

\noindent\textbf{Which design choices improve caption prediction?}
\label{sec:ablations}
\Cref{tab:caption_design_ablation} examines separating content from
appearance learning and providing explicit scene context. In Panel A, joint
training starts from the pretrained model; from the same trained content
model, a curriculum updates that predictor to also generate appearance,
whereas our two-stage approach fits a separate appearance adapter. Two-stage
learning keeps much higher content/time accuracy and Spatial IoU; the
alternatives reach lower color error only by sacrificing wording, timing, and
placement. Separate parameters thus keep presentation learning from
overwriting caption content.

Panel B removes each input in training and inference under the same
data, schedule, and retry policy. Every input contributes: removing any one
lowers content/time correspondence and Spatial IoU. Scene video matters most,
with the sharpest drop in every metric; visual context drives caption
selection and placement. Removing person information lowers Spatial IoU more
than removing the transcript, as it links speech to screen positions, and
removing audio lowers \sodallm{} despite the retained transcript. The model
thus applies the show's conventions to each scene.

%% file: tables/main_caption_comparison.tex
\begin{table*}[t]
\centering
\begingroup
\small
\renewcommand{\arraystretch}{0.95}
\setlength{\tabcolsep}{5pt}
\newcommand{\pending}{\textnormal{[TO DO]}}
\newcommand{\methodfamily}[1]{\rowcolor{gray!10}\Block[l]{1-7}{\textbf{#1}}\\}
\newcommand{\resultrow}[7]{#1 & #2 & #3 & #4 & #5 & #6 & #7 \\}
\begin{NiceTabular*}{\linewidth}{@{\extracolsep{\fill}}lcccccc@{}}
\toprule
\Block[l]{2-1}{Method} & \multicolumn{2}{c}{Content / Timing}
& \multicolumn{4}{c}{Layout / Styling} \\
\cmidrule(lr){2-3}\cmidrule(lr){4-7}
& \sodallm{} $\uparrow$ & Time-F1 $\uparrow$
& Spatial IoU $\uparrow$ & Position err.\ (\%) $\downarrow$
& Size err.\ (\%) $\downarrow$ & Color $\Delta E_{00}$ $\downarrow$ \\
\midrule
\Block[l]{1-7}{\textbf{(A) Korean}} \\
\methodfamily{Speech Transcription}
\resultrow{MOSS~\cite{yu2026moss}}{23.06}{45.71}{--}{--}{--}{--}
\resultrow{Whisper large-v3~\cite{radford2023whisper}}{21.97}{41.56}{--}{--}{--}{--}
\methodfamily{Zero-Shot Caption Generation}
\resultrow{Qwen3-Omni~\cite{xu2025qwen3omni}}{3.86}{10.12}{0.0110}{23.17}{67.89}{18.89}
\resultrow{MiniCPM-o 4.5~\cite{cui2026minicpmo}}{7.42}{18.03}{0.0000}{37.30}{71.43}{22.57}
\methodfamily{Agent-Based Video Editing}
\resultrow{UniVA~\cite{liang2025univa} + Qwen3-Omni}{12.24}{28.51}{0.0088}{24.33}{87.28}{15.95}
\resultrow{ExpressEdit~\cite{tilekbay2024expressedit} + Qwen3-Omni}{7.52}{18.33}{0.0408}{23.49}{54.99}{17.61}
\midrule
\rowcolor{oursrow}\resultrow{\textbf{LED (Ours)}}{\textbf{29.08}}{\textbf{57.45}}{\textbf{0.1135}}{\textbf{13.11}}{\textbf{34.19}}{\textbf{14.56}}
\midrule
\Block[l]{1-7}{\textbf{(B) Japanese}} \\
\methodfamily{Speech Transcription}
\resultrow{MOSS~\cite{yu2026moss}}{10.97}{24.23}{--}{--}{--}{--}
\resultrow{Whisper large-v3~\cite{radford2023whisper}}{9.67}{24.39}{--}{--}{--}{--}
\methodfamily{Zero-Shot Caption Generation}
\resultrow{Qwen3-Omni~\cite{xu2025qwen3omni}}{3.44}{13.09}{0.0209}{34.33}{71.53}{35.22}
\resultrow{MiniCPM-o 4.5~\cite{cui2026minicpmo}}{2.00}{6.02}{0.0002}{42.21}{188.29}{43.53}
\methodfamily{Agent-Based Video Editing}
\resultrow{UniVA~\cite{liang2025univa} + Qwen3-Omni}{7.53}{23.00}{0.0141}{25.93}{72.20}{33.12}
\resultrow{ExpressEdit~\cite{tilekbay2024expressedit} + Qwen3-Omni}{5.05}{17.99}{0.0228}{30.19}{63.24}{41.05}
\midrule
\rowcolor{oursrow}\resultrow{\textbf{LED (Ours)}}{\textbf{13.78}}{\textbf{34.21}}{\textbf{0.1739}}{\textbf{12.55}}{\textbf{34.85}}{\textbf{25.11}}
\bottomrule
\end{NiceTabular*}
\endgroup
\caption{\textbf{Comparison of caption editing on held-out episodes.}
Layout and styling are measured on predicted captions matched to references
using content and timing.
Bold marks the best score per language; -- denotes an attribute not
predicted.}
\label{tab:main_caption_comparison}
\end{table*}

%% file: tables/caption_design_ablation.tex
\begin{table}[t]
\centering
\begingroup
\small
\renewcommand{\arraystretch}{0.95}
\setlength{\tabcolsep}{1.8pt}
\newcommand{\pending}{\textnormal{[TO DO]}}
\newcommand{\inputrow}[1]{#1 & \pending & \pending & \pending & \pending \\}
\newcommand{\wo}{\hspace{0.5em}w/o}%
\begin{NiceTabular*}{\linewidth}{@{\extracolsep{\fill}}lcccc@{}}
\toprule
\Block[l]{2-1}{Setting} & \multicolumn{2}{c}{Content / Timing}
& \multicolumn{2}{c}{Layout / Styling} \\
\cmidrule(lr){2-3}\cmidrule(lr){4-5}
& \sodallm{} $\uparrow$ & Time-F1 $\uparrow$
& Spatial IoU $\uparrow$ & Color $\Delta E_{00}$ $\downarrow$ \\
\midrule
\rowcolor{gray!10}\Block[l]{1-5}{\textbf{(A) Training Strategy}} \\
\rowcolor{oursrow}Two-stage$^\dagger$ & \textbf{29.08} & \textbf{57.45} & \textbf{0.1135} & 14.56 \\
Curriculum & 22.68 & 45.66 & 0.0448 & 12.01 \\
Joint & 15.51 & 46.39 & 0.0331 & \textbf{9.61} \\
\midrule
\rowcolor{gray!10}\Block[l]{1-5}{\textbf{(B) Input Context}} \\
\rowcolor{oursrow}All inputs$^\dagger$ & \textbf{29.08} & \textbf{57.45} & \textbf{0.1135} & \textbf{14.56} \\
\wo{} ASR & 22.40 & 42.73 & 0.0972 & 14.59 \\
\wo{} Person & 21.09 & 41.39 & 0.0778 & 14.87 \\
\wo{} Video & 12.97 & 31.55 & 0.0216 & 18.63 \\
\wo{} Audio & 26.17 & 49.47 & 0.1005 & 15.27 \\
\bottomrule
\end{NiceTabular*}
\endgroup
\caption{\textbf{Ablation study on training strategy and input context on the Korean show.}
(A) compares joint training, curriculum learning, and two-stage learning
for caption content and appearance prediction.
(B) examines the contribution of speech transcripts, person observations,
scene video, and audio by removing each input during both training and inference.
$^\dagger$Our final model.}
\label{tab:caption_design_ablation}
\end{table}

%% file: tables/editorial_human_comparison.tex
\begin{table}[t]
\centering
\begingroup
\small
\renewcommand{\arraystretch}{1.05}
\setlength{\tabcolsep}{3pt}
\newcommand{\pending}{\textnormal{[TO DO]}}
\definecolor{winC}{HTML}{B9DCF2}%
\definecolor{tieC}{HTML}{E4E4E4}%
\definecolor{lossC}{HTML}{F6CDBF}%
\newcommand{\wtlnum}[3]{%
 \pgfmathparse{or(and(#1<10,#2>=0.14),#2>=0.24)}%
 \ifnum\pgfmathresult=1
  \node[inner sep=0pt, font=\fontsize{6.5}{6.5}\selectfont, text=labInk] at (#3,0) {#1};%
 \fi}
\newcommand{\wtl}[3]{\begin{tikzpicture}[baseline=-.62ex, x=1cm, y=1cm]
 \pgfmathsetmacro{\wtot}{#1+#2+#3}%
 \pgfmathsetmacro{\wa}{1.05*#1/\wtot}\pgfmathsetmacro{\wb}{1.05*#2/\wtot}%
 \pgfmathsetmacro{\wc}{1.05-\wa-\wb}%
 \fill[winC] (0,-.15) rectangle (\wa,.15);
 \fill[tieC] (\wa,-.15) rectangle ({\wa+\wb},.15);
 \fill[lossC] ({\wa+\wb},-.15) rectangle (1.05,.15);
 \pgfmathsetmacro{\ca}{\wa/2}\pgfmathsetmacro{\cb}{\wa+\wb/2}\pgfmathsetmacro{\cc}{\wa+\wb+\wc/2}%
 \wtlnum{#1}{\wa}{\ca}\wtlnum{#2}{\wb}{\cb}\wtlnum{#3}{\wc}{\cc}
\end{tikzpicture}}
\newcommand{\sw}[1]{\textcolor{#1}{\rule{.62em}{.62em}}}
\begin{NiceTabular*}{\linewidth}{@{\extracolsep{\fill}}lcccc@{}}
\toprule
\Block[l]{2-1}{Ours vs.}
& \multicolumn{4}{c}{\sw{winC}\,Win\enspace\sw{tieC}\,Tie\enspace\sw{lossC}\,Loss} \\
\cmidrule(lr){2-5}
& Context & Timing & Presentation & Overall \\
\midrule
\rowcolor{gray!10}\Block[l]{1-5}{\textbf{(A) Korean}} \\
MOSS~\cite{yu2026moss} & \wtl{62}{50}{16} & \wtl{45}{64}{19} & \wtl{73}{29}{26} & \wtl{69}{30}{29} \\
Qwen3-Omni~\cite{xu2025qwen3omni} & \wtl{112}{14}{2} & \wtl{108}{19}{1} & \wtl{123}{5}{0} & \wtl{117}{10}{1} \\
UniVA~\cite{liang2025univa} & \wtl{110}{15}{3} & \wtl{94}{32}{2} & \wtl{122}{4}{2} & \wtl{116}{11}{1} \\
\hdottedline
Reference & \wtl{39}{51}{38} & \wtl{31}{63}{34} & \wtl{46}{26}{56} & \wtl{44}{32}{52} \\
\midrule
\rowcolor{gray!10}\Block[l]{1-5}{\textbf{(B) Japanese}} \\
MOSS~\cite{yu2026moss} & \wtl{39}{33}{24} & \wtl{29}{31}{36} & \wtl{44}{30}{22} & \wtl{48}{21}{27} \\
Qwen3-Omni~\cite{xu2025qwen3omni} & \wtl{86}{8}{2} & \wtl{82}{11}{3} & \wtl{90}{5}{1} & \wtl{84}{9}{3} \\
UniVA~\cite{liang2025univa} & \wtl{78}{13}{5} & \wtl{81}{13}{2} & \wtl{88}{7}{1} & \wtl{85}{9}{2} \\
\hdottedline
Reference & \wtl{28}{33}{35} & \wtl{28}{36}{32} & \wtl{31}{16}{49} & \wtl{35}{22}{39} \\
\bottomrule
\end{NiceTabular*}
\endgroup
\caption{\textbf{User study on caption editing.}
Sixteen Korean and twelve Japanese raters compare our method with
representative baselines on eight randomly selected clips.
To present MOSS well, we show its ASR text and times as white, black-outlined
bottom-center subtitles at the median training caption size. Reference shows
editor captions.}
\label{tab:editorial_human}
\end{table}

%% file: figures/caption_results_v3.tex
\begin{figure*}[t]
\centering
\definecolor{oursBand}{HTML}{E4F2F9}
\definecolor{predOrange}{HTML}{E8590C}
\definecolor{predRed}{HTML}{D62828}
\begin{tikzpicture}[x=1pt,y=1pt]
\fill[labGreen, rounded corners=2.5pt] (13.00,0) rectangle (125.63,-10.00);
\node[anchor=base, inner sep=0, text=labInk, font=\labbf\fontsize{7}{8}\selectfont] at (69.32,-7.50) {Reference};
\node[anchor=north, inner sep=0, text=labDark, font=\labfont\fontsize{6.2}{7.2}\selectfont] at (69.32,-11.60) {original edit};
\fill[labLavender, rounded corners=2.5pt] (128.83,0) rectangle (241.47,-10.00);
\node[anchor=base, inner sep=0, text=labInk, font=\labbf\fontsize{7}{8}\selectfont] at (185.15,-7.50) {Zero-shot MLLM};
\node[anchor=north, inner sep=0, text=labDark, font=\labfont\fontsize{6.2}{7.2}\selectfont] at (185.15,-11.60) {MiniCPM-o 4.5};
\fill[labYellow, rounded corners=2.5pt] (244.67,0) rectangle (357.30,-10.00);
\node[anchor=base, inner sep=0, text=labInk, font=\labbf\fontsize{7}{8}\selectfont] at (300.99,-7.50) {Editing agent};
\node[anchor=north, inner sep=0, text=labDark, font=\labfont\fontsize{6.2}{7.2}\selectfont] at (300.99,-11.60) {UniVA + Qwen3-Omni};
\fill[labBlue, rounded corners=2.5pt] (360.50,0) rectangle (473.14,-10.00);
\node[anchor=base, inner sep=0, text=labInk, font=\labbf\fontsize{7}{8}\selectfont] at (416.82,-7.50) {Ours};
\node[anchor=north, inner sep=0, text=labDark, font=\labfont\fontsize{6.2}{7.2}\selectfont] at (416.82,-11.60) {LED};
\node[anchor=north west, inner sep=0] at (13.00,-22.00) {\includegraphics[width=112.63pt]{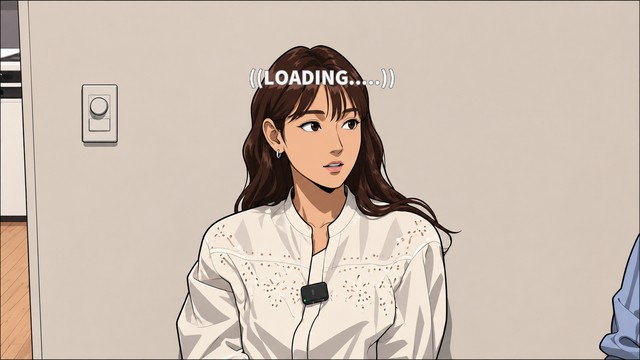}};
\fill[labPanel] (13.00,-85.36) rectangle (125.63,-95.36);
\node[anchor=center, inner sep=0, text width=106.63pt, align=center, text=labInk, font=\labfont\fontsize{6.4}{7.0}\selectfont] at (69.32,-90.36) {``((LOADING.....))''};
\draw[labLine, line width=.4pt] (13.00,-22.00) rectangle (125.63,-95.36);
\draw[labLine, line width=.4pt] (13.00,-85.36) -- (125.63,-85.36);
\node[anchor=north west, inner sep=0] at (128.83,-22.00) {\includegraphics[width=112.63pt]{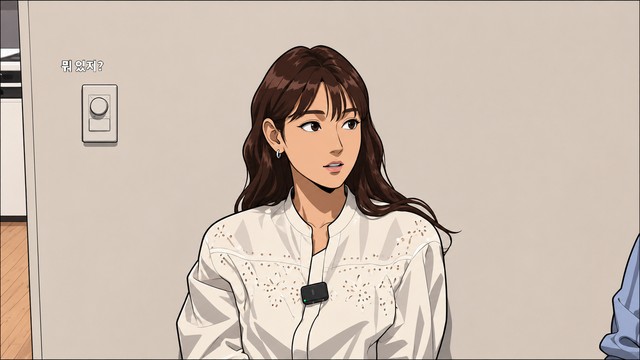}};
\draw[white, line width=1.6pt, rounded corners=1pt] (170.94,-32.17) rectangle (200.15,-39.46);
\draw[labInk, line width=.8pt, dash pattern=on 2.2pt off 1.4pt, rounded corners=1pt] (170.94,-32.17) rectangle (200.15,-39.46);
\draw[white, line width=1.7pt, rounded corners=1pt] (137.77,-30.76) rectangle (148.85,-36.56);
\draw[predOrange, line width=1pt, rounded corners=1pt] (137.77,-30.76) rectangle (148.85,-36.56);
\fill[labPanel] (128.83,-85.36) rectangle (241.47,-95.36);
\node[anchor=center, inner sep=0, text width=106.63pt, align=center, text=labInk, font=\labfont\fontsize{6.4}{7.0}\selectfont] at (185.15,-90.36) {``What was it?''};
\draw[labLine, line width=.4pt] (128.83,-22.00) rectangle (241.47,-95.36);
\draw[labLine, line width=.4pt] (128.83,-85.36) -- (241.47,-85.36);
\node[anchor=north west, inner sep=0] at (244.67,-22.00) {\includegraphics[width=112.63pt]{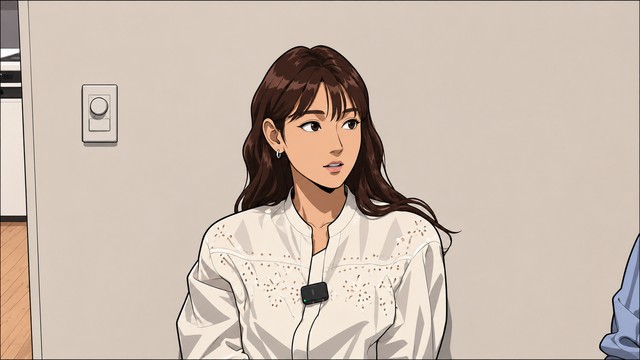}};
\draw[white, line width=1.6pt, rounded corners=1pt] (286.78,-32.17) rectangle (315.99,-39.46);
\draw[labInk, line width=.8pt, dash pattern=on 2.2pt off 1.4pt, rounded corners=1pt] (286.78,-32.17) rectangle (315.99,-39.46);
\fill[labPanel] (244.67,-85.36) rectangle (357.30,-95.36);
\node[anchor=center, inner sep=0, text width=106.63pt, align=center, text=labInk, font=\labfont\fontsize{6.4}{7.0}\selectfont] at (300.99,-90.36) {{\color{labMid}No caption shown at this moment}};
\draw[labLine, line width=.4pt] (244.67,-22.00) rectangle (357.30,-95.36);
\draw[labLine, line width=.4pt] (244.67,-85.36) -- (357.30,-85.36);
\node[anchor=north west, inner sep=0] at (360.50,-22.00) {\includegraphics[width=112.63pt]{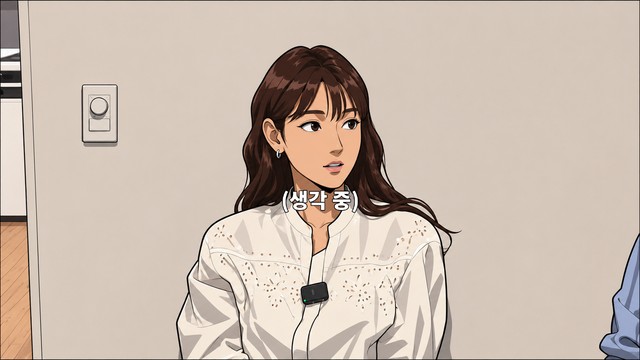}};
\draw[white, line width=1.6pt, rounded corners=1pt] (402.61,-32.17) rectangle (431.82,-39.46);
\draw[labInk, line width=.8pt, dash pattern=on 2.2pt off 1.4pt, rounded corners=1pt] (402.61,-32.17) rectangle (431.82,-39.46);
\draw[white, line width=1.7pt, rounded corners=1pt] (408.33,-53.55) rectangle (425.40,-61.29);
\draw[predOrange, line width=1pt, rounded corners=1pt] (408.33,-53.55) rectangle (425.40,-61.29);
\fill[oursBand] (360.50,-85.36) rectangle (473.14,-95.36);
\node[anchor=center, inner sep=0, text width=106.63pt, align=center, text=labInk, font=\labfont\fontsize{6.4}{7.0}\selectfont] at (416.82,-90.36) {``(Thinking)''};
\draw[labAccent, line width=1pt] (360.50,-22.00) rectangle (473.14,-95.36);
\draw[labAccent, line width=.5pt] (360.50,-85.36) -- (473.14,-85.36);
\node[anchor=north west, inner sep=0] at (13.00,-98.36) {\includegraphics[width=112.63pt]{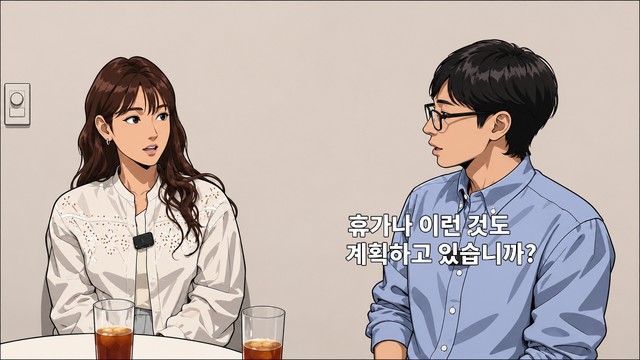}};
\fill[labPanel] (13.00,-161.71) rectangle (125.63,-178.71);
\node[anchor=center, inner sep=0, text width=106.63pt, align=center, text=labInk, font=\labfont\fontsize{6.4}{7.0}\selectfont] at (69.32,-170.21) {``Are you planning a vacation\\or anything like that?''};
\draw[labLine, line width=.4pt] (13.00,-98.36) rectangle (125.63,-178.71);
\draw[labLine, line width=.4pt] (13.00,-161.71) -- (125.63,-161.71);
\node[anchor=north west, inner sep=0] at (128.83,-98.36) {\includegraphics[width=112.63pt]{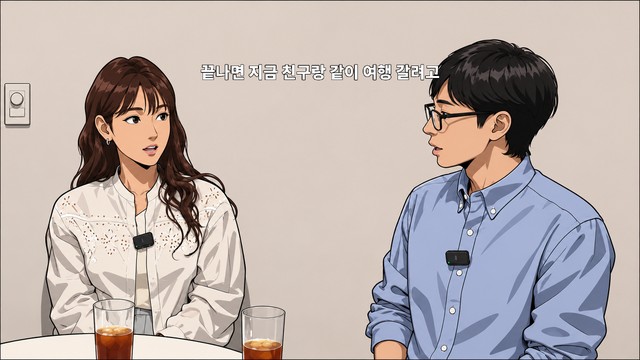}};
\draw[white, line width=1.6pt, rounded corners=1pt] (187.75,-134.13) rectangle (225.14,-146.97);
\draw[labInk, line width=.8pt, dash pattern=on 2.2pt off 1.4pt, rounded corners=1pt] (187.75,-134.13) rectangle (225.14,-146.97);
\draw[white, line width=1.7pt, rounded corners=1pt] (162.32,-107.82) rectangle (208.07,-114.32);
\draw[predOrange, line width=1pt, rounded corners=1pt] (162.32,-107.82) rectangle (208.07,-114.32);
\fill[labPanel] (128.83,-161.71) rectangle (241.47,-178.71);
\node[anchor=center, inner sep=0, text width=106.63pt, align=center, text=labInk, font=\labfont\fontsize{6.4}{7.0}\selectfont] at (185.15,-170.21) {``Afterward, I'm planning to\\travel with a friend.''};
\draw[labLine, line width=.4pt] (128.83,-98.36) rectangle (241.47,-178.71);
\draw[labLine, line width=.4pt] (128.83,-161.71) -- (241.47,-161.71);
\node[anchor=north west, inner sep=0] at (244.67,-98.36) {\includegraphics[width=112.63pt]{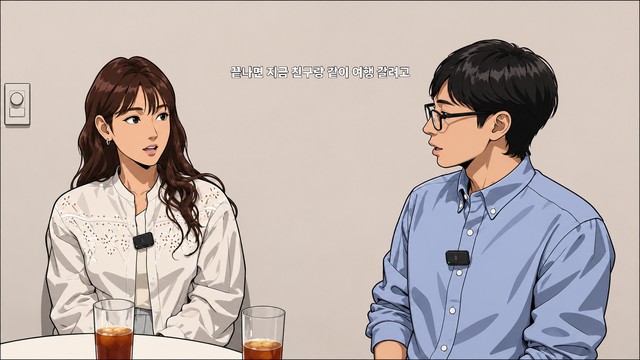}};
\draw[white, line width=1.6pt, rounded corners=1pt] (303.59,-134.13) rectangle (340.98,-146.97);
\draw[labInk, line width=.8pt, dash pattern=on 2.2pt off 1.4pt, rounded corners=1pt] (303.59,-134.13) rectangle (340.98,-146.97);
\draw[white, line width=1.7pt, rounded corners=1pt] (283.43,-108.17) rectangle (318.63,-113.97);
\draw[predOrange, line width=1pt, rounded corners=1pt] (283.43,-108.17) rectangle (318.63,-113.97);
\fill[labPanel] (244.67,-161.71) rectangle (357.30,-178.71);
\node[anchor=center, inner sep=0, text width=106.63pt, align=center, text=labInk, font=\labfont\fontsize{6.4}{7.0}\selectfont] at (300.99,-170.21) {``Afterward, I'm planning to\\travel with a friend.''};
\draw[labLine, line width=.4pt] (244.67,-98.36) rectangle (357.30,-178.71);
\draw[labLine, line width=.4pt] (244.67,-161.71) -- (357.30,-161.71);
\node[anchor=north west, inner sep=0] at (360.50,-98.36) {\includegraphics[width=112.63pt]{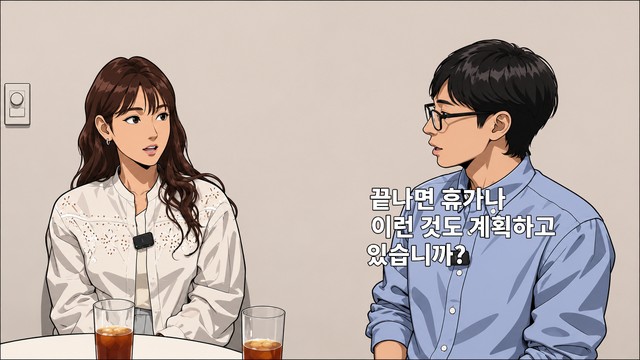}};
\draw[white, line width=1.6pt, rounded corners=1pt] (419.42,-134.13) rectangle (456.81,-146.97);
\draw[labInk, line width=.8pt, dash pattern=on 2.2pt off 1.4pt, rounded corners=1pt] (419.42,-134.13) rectangle (456.81,-146.97);
\draw[white, line width=1.7pt, rounded corners=1pt] (423.20,-129.38) rectangle (460.15,-147.15);
\draw[predOrange, line width=1pt, rounded corners=1pt] (423.20,-129.38) rectangle (460.15,-147.15);
\fill[oursBand] (360.50,-161.71) rectangle (473.14,-178.71);
\node[anchor=center, inner sep=0, text width=106.63pt, align=center, text=labInk, font=\labfont\fontsize{6.4}{7.0}\selectfont] at (416.82,-170.21) {``Are you planning a vacation or\\anything like that afterward?''};
\draw[labAccent, line width=1pt] (360.50,-98.36) rectangle (473.14,-178.71);
\draw[labAccent, line width=.5pt] (360.50,-161.71) -- (473.14,-161.71);
\node[anchor=north west, inner sep=0] at (13.00,-184.71) {\includegraphics[width=112.63pt]{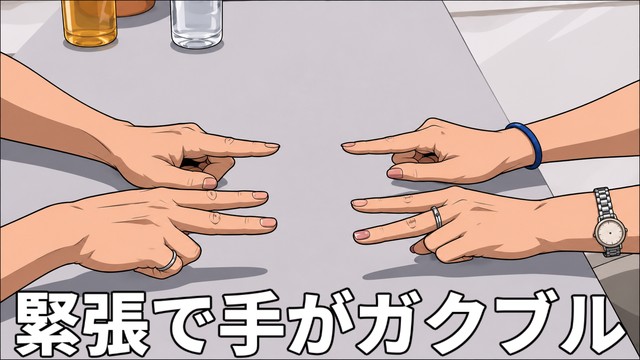}};
\fill[labPanel] (13.00,-248.07) rectangle (125.63,-258.07);
\node[anchor=center, inner sep=0, text width=106.63pt, align=center, text=labInk, font=\labfont\fontsize{6.4}{7.0}\selectfont] at (69.32,-253.07) {``Hands trembling with nerves.''};
\draw[labLine, line width=.4pt] (13.00,-184.71) rectangle (125.63,-258.07);
\draw[labLine, line width=.4pt] (13.00,-248.07) -- (125.63,-248.07);
\node[anchor=north west, inner sep=0] at (128.83,-184.71) {\includegraphics[width=112.63pt]{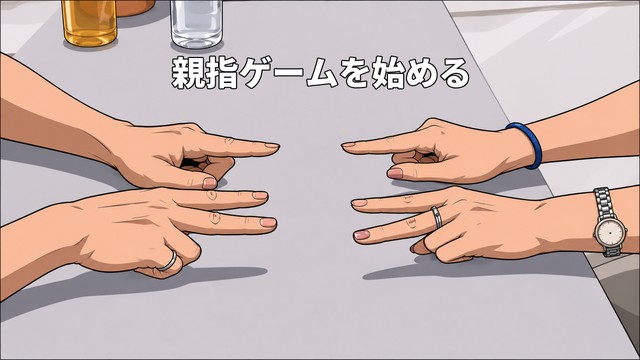}};
\draw[white, line width=1.6pt, rounded corners=1pt] (129.43,-233.34) rectangle (240.87,-247.47);
\draw[labInk, line width=.8pt, dash pattern=on 2.2pt off 1.4pt, rounded corners=1pt] (129.43,-233.34) rectangle (240.87,-247.47);
\draw[white, line width=1.7pt, rounded corners=1pt] (157.13,-192.59) rectangle (213.26,-202.35);
\draw[predOrange, line width=1pt, rounded corners=1pt] (157.13,-192.59) rectangle (213.26,-202.35);
\fill[labPanel] (128.83,-248.07) rectangle (241.47,-258.07);
\node[anchor=center, inner sep=0, text width=106.63pt, align=center, text=labInk, font=\labfont\fontsize{6.4}{7.0}\selectfont] at (185.15,-253.07) {``Starting a thumb game.''};
\draw[labLine, line width=.4pt] (128.83,-184.71) rectangle (241.47,-258.07);
\draw[labLine, line width=.4pt] (128.83,-248.07) -- (241.47,-248.07);
\node[anchor=north west, inner sep=0] at (244.67,-184.71) {\includegraphics[width=112.63pt]{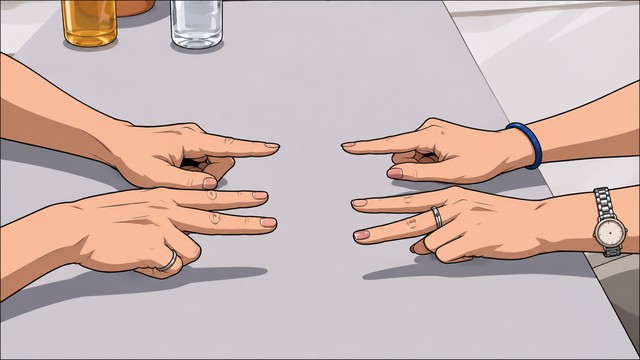}};
\draw[white, line width=1.6pt, rounded corners=1pt] (245.27,-233.34) rectangle (356.70,-247.47);
\draw[labInk, line width=.8pt, dash pattern=on 2.2pt off 1.4pt, rounded corners=1pt] (245.27,-233.34) rectangle (356.70,-247.47);
\fill[labPanel] (244.67,-248.07) rectangle (357.30,-258.07);
\node[anchor=center, inner sep=0, text width=106.63pt, align=center, text=labInk, font=\labfont\fontsize{6.4}{7.0}\selectfont] at (300.99,-253.07) {{\color{labMid}No caption shown at this moment}};
\draw[labLine, line width=.4pt] (244.67,-184.71) rectangle (357.30,-258.07);
\draw[labLine, line width=.4pt] (244.67,-248.07) -- (357.30,-248.07);
\node[anchor=north west, inner sep=0] at (360.50,-184.71) {\includegraphics[width=112.63pt]{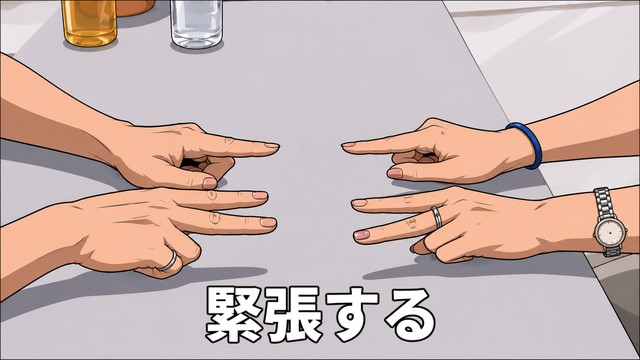}};
\draw[white, line width=1.6pt, rounded corners=1pt] (361.10,-233.34) rectangle (472.54,-247.47);
\draw[labInk, line width=.8pt, dash pattern=on 2.2pt off 1.4pt, rounded corners=1pt] (361.10,-233.34) rectangle (472.54,-247.47);
\draw[white, line width=1.7pt, rounded corners=1pt] (394.69,-232.98) rectangle (439.04,-247.14);
\draw[predOrange, line width=1pt, rounded corners=1pt] (394.69,-232.98) rectangle (439.04,-247.14);
\fill[oursBand] (360.50,-248.07) rectangle (473.14,-258.07);
\node[anchor=center, inner sep=0, text width=106.63pt, align=center, text=labInk, font=\labfont\fontsize{6.4}{7.0}\selectfont] at (416.82,-253.07) {``Feeling nervous.''};
\draw[labAccent, line width=1pt] (360.50,-184.71) rectangle (473.14,-258.07);
\draw[labAccent, line width=.5pt] (360.50,-248.07) -- (473.14,-248.07);
\node[anchor=north west, inner sep=0] at (13.00,-261.07) {\includegraphics[width=112.63pt]{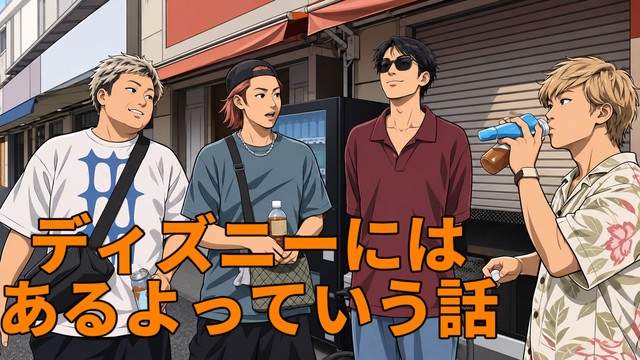}};
\fill[labPanel] (13.00,-324.43) rectangle (125.63,-341.43);
\node[anchor=center, inner sep=0, text width=106.63pt, align=center, text=labInk, font=\labfont\fontsize{6.4}{7.0}\selectfont] at (69.32,-332.93) {``They say you can find it at Disney.''};
\draw[labLine, line width=.4pt] (13.00,-261.07) rectangle (125.63,-341.43);
\draw[labLine, line width=.4pt] (13.00,-324.43) -- (125.63,-324.43);
\node[anchor=north west, inner sep=0] at (128.83,-261.07) {\includegraphics[width=112.63pt]{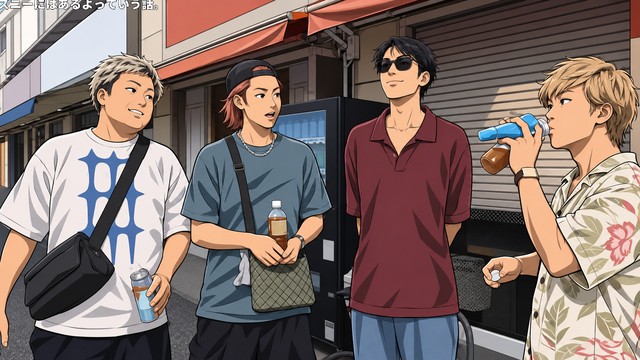}};
\draw[white, line width=1.6pt, rounded corners=1pt] (129.43,-296.23) rectangle (218.63,-322.71);
\draw[labInk, line width=.8pt, dash pattern=on 2.2pt off 1.4pt, rounded corners=1pt] (129.43,-296.23) rectangle (218.63,-322.71);
\draw[white, line width=1.7pt, rounded corners=1pt] (129.43,-261.67) rectangle (158.44,-264.63);
\draw[predOrange, line width=1pt, rounded corners=1pt] (129.43,-261.67) rectangle (158.44,-264.63);
\fill[labPanel] (128.83,-324.43) rectangle (241.47,-341.43);
\node[anchor=center, inner sep=0, text width=106.63pt, align=center, text=labInk, font=\labfont\fontsize{6.4}{7.0}\selectfont] at (185.15,-332.93) {``So, yes, they say you\\can find it at Disney.''};
\draw[labLine, line width=.4pt] (128.83,-261.07) rectangle (241.47,-341.43);
\draw[labLine, line width=.4pt] (128.83,-324.43) -- (241.47,-324.43);
\node[anchor=north west, inner sep=0] at (244.67,-261.07) {\includegraphics[width=112.63pt]{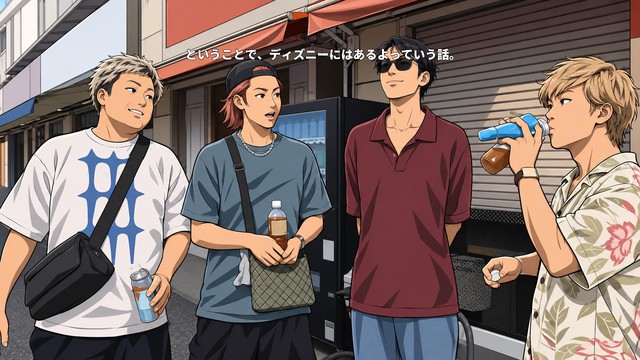}};
\draw[white, line width=1.6pt, rounded corners=1pt] (245.27,-296.23) rectangle (334.46,-322.71);
\draw[labInk, line width=.8pt, dash pattern=on 2.2pt off 1.4pt, rounded corners=1pt] (245.27,-296.23) rectangle (334.46,-322.71);
\draw[white, line width=1.7pt, rounded corners=1pt] (275.69,-267.72) rectangle (326.37,-273.52);
\draw[predOrange, line width=1pt, rounded corners=1pt] (275.69,-267.72) rectangle (326.37,-273.52);
\fill[labPanel] (244.67,-324.43) rectangle (357.30,-341.43);
\node[anchor=center, inner sep=0, text width=106.63pt, align=center, text=labInk, font=\labfont\fontsize{6.4}{7.0}\selectfont] at (300.99,-332.93) {``So, they say you\\can find it at Disney.''};
\draw[labLine, line width=.4pt] (244.67,-261.07) rectangle (357.30,-341.43);
\draw[labLine, line width=.4pt] (244.67,-324.43) -- (357.30,-324.43);
\node[anchor=north west, inner sep=0] at (360.50,-261.07) {\includegraphics[width=112.63pt]{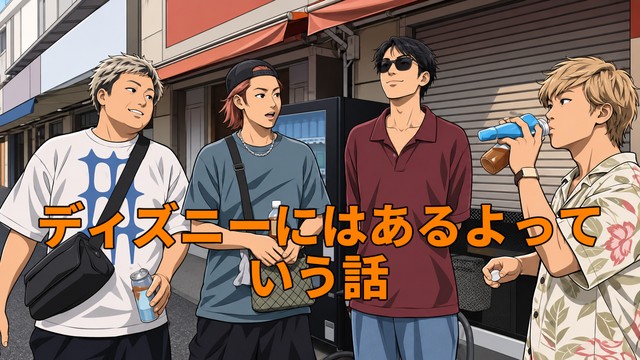}};
\draw[white, line width=1.6pt, rounded corners=1pt] (361.10,-296.23) rectangle (450.30,-322.71);
\draw[labInk, line width=.8pt, dash pattern=on 2.2pt off 1.4pt, rounded corners=1pt] (361.10,-296.23) rectangle (450.30,-322.71);
\draw[white, line width=1.7pt, rounded corners=1pt] (365.39,-294.47) rectangle (468.07,-315.93);
\draw[predOrange, line width=1pt, rounded corners=1pt] (365.39,-294.47) rectangle (468.07,-315.93);
\fill[oursBand] (360.50,-324.43) rectangle (473.14,-341.43);
\node[anchor=center, inner sep=0, text width=106.63pt, align=center, text=labInk, font=\labfont\fontsize{6.4}{7.0}\selectfont] at (416.82,-332.93) {``They say you can find it at Disney.''};
\draw[labAccent, line width=1pt] (360.50,-261.07) rectangle (473.14,-341.43);
\draw[labAccent, line width=.5pt] (360.50,-324.43) -- (473.14,-324.43);
\draw[labLine, line width=.6pt] (5.20,-22.00) -- (5.20,-178.71);
\node[rotate=90, anchor=south, inner sep=0, font=\labbf\fontsize{7}{8}\selectfont, text=labInk] at (3.80,-100.36) {Korean};
\draw[labLine, line width=.6pt] (5.20,-184.71) -- (5.20,-341.43);
\node[rotate=90, anchor=south, inner sep=0, font=\labbf\fontsize{7}{8}\selectfont, text=labInk] at (3.80,-263.07) {Japanese};
\end{tikzpicture}
\caption{\textbf{Qualitative comparison on held-out episodes.}
Rows show moments from Korean (top) and Japanese (bottom) shows; bands give
English translations of the displayed captions. Dashed boxes mark the
reference caption region and solid boxes the predicted one. The
zero-shot MLLM and the
editing agent show small captions at the top of the frame, mostly restating
speech, or none, whereas our model selects a short editorial caption and places
it near the relevant person or action in a style close to the reference.
\capnote{All methods run on the original videos; frames are stylized only for
display to protect participants' likeness, and captions show each method's
actual output.}}
\label{fig:caption_results}
\end{figure*}

%% file: sections/07_conclusion.tex
\section{Conclusion}
\label{sec:conclusion}
We framed caption editing for unscripted entertainment as learning editorial
decisions, namely what to caption, when, and how it should look, and
represented these decisions as executable caption programs. LED learns them
from finished shows: caption programs recovered from edited episodes supervise
an audiovisual MLLM that predicts content and then appearance, and a
deterministic renderer draws the result as an editable caption track. On
Korean and Japanese shows, our model outperforms transcription, zero-shot
MLLMs, and editing agents in content, timing, and appearance, and raters
prefer its captions overall.

\noindent\textbf{Discussion and future directions.}
Executable programs make this setting practical in two ways. They allow
supervision to come from shows that editors have already finished, without
manual annotation, and they let editors accept, revise, or reject each
predicted caption. Pretrained modules recover this supervision, but the
learned predictor makes every caption decision. Per-show training is
a feature, not a limitation: editors follow each show's conventions, which the
model learns from relatively few finished episodes. Extending the
programs to richer editorial graphics, such as animated effects, is a natural
next step.